\ifdefined\directlua
\DocumentMetadata{
 pdfversion=2.0,pdfstandard=ua-2,
 testphase=latest,
 tagging=on,
 tagging-setup={math/setup=mathml-SE},
 lang = en
 }
\fi

\documentclass[acmtog,nonacm]{acmart}
\usepackage{adjustbox}
\usepackage{multirow}
\usepackage{float}
\providecommand{\symbf}[1]{\boldsymbol{#1}}

\AtBeginDocument{%
  }

\setcopyright{none}
\acmDOI{}
\renewcommand{\footnotetextcopyrightpermission}[1]{}

\acmISBN{978-1-4503-XXXX-X/2018/06}

\begin{document}

\title{PivotSplat: Geometrically Accurate Feed-Forward Gaussian Splatting from Dense Views}

\author{Yibin Zhao}
\orcid{0009-0006-2025-5555}
\authornote{Both authors contributed equally to this research.}
\email{Y20230063@mail.ecust.edu.cn}
\affiliation{%
  \institution{East China University of Science and Technology}
  \city{Shanghai}
  \country{China}
}

\author{Yihan Pan}
\orcid{0009-0005-5095-4739}
\authornotemark[2]
\email{pyh@sou.edu.cn}
\affiliation{%
  \institution{Shanghai Open University}
  \city{Shanghai}
  \country{China}
}

\author{Wenli Yang}
\orcid{0009-0008-6128-9449}
\email{Y30260694@mail.ecust.edu.cn}
\affiliation{%
  \institution{East China University of Science and Technology}
  \city{Shanghai}
  \country{China}
}

\author{Jun Nan}
\orcid{0009-0009-0118-460X}
\email{Y20240039@mail.ecust.edu.cn}
\affiliation{%
  \institution{East China University of Science and Technology}
  \city{Shanghai}
  \country{China}
}

\author{Jianjun Yi}
\correspondingauthor
\orcid{0000-0003-0899-177X}
\email{jjyi@ecust.edu.cn}
\affiliation{%
  \institution{East China University of Science and Technology}
  \city{Shanghai}
  \country{China}
}

\author{Fei Ren}
\email{renfei\_149@163.com}
\affiliation{%
  \institution{
Shanghai Aerospace Equipments Manufacturer Co., Ltd.}
  \city{Shanghai}
  \country{China}
}

\renewcommand{\shortauthors}{Zhao et al.}

\begin{abstract}
3D Gaussian Splatting (3DGS) has shown potential for 3D reconstruction and novel view synthesis. Feed-forward 3DGS methods avoid costly per-scene optimization. However, obtaining accurate 3DGS in a single forward pass remains challenging when facing dense unposed images. In this paper, we present \textbf{PivotSplat}, a geometrically accurate feed-forward 3DGS method designed for dense-view images. PivotSplat uses a frozen visual foundation model (VFM) as the backbone to predict per-view camera parameters, depth maps, and patch tokens, which are then unprojected into 3D tokens. 
A training-free, similarity-based 3D token merging strategy then aggregates redundant tokens across dense views, so that the number of Gaussian primitives scales adaptively with scene content. 
Merged tokens are decoded by a geometry-appearance decoupled Gaussian decoder, which injects geometry tokens into appearance decoding. With shared weights and layer-index embeddings, the decoder further supports flexible adjustment of the number of attention layers at inference time. 
During training, stochastic solid volume rendering enables accurate depth rendering and thus provides stronger geometric supervision.
PivotSplat introduces only 112.6M trainable parameters on top of the frozen VFM and requires 60 GPU-hours for additional training.
Extensive experiments on Replica, TUM, and DL3DV show that PivotSplat significantly outperforms state-of-the-art methods in RGB-D view synthesis across various numbers of inputs, while effectively controlling the number of Gaussian primitives and GPU memory consumption.
\end{abstract}

\begin{teaserfigure}
 \includegraphics[width=\textwidth,
 alt={Overview of PivotSplat. Multiple unposed input images are fed into the
  network, which outputs a reconstructed 3D Gaussian scene together with
  rendered RGB images and depth maps.}]{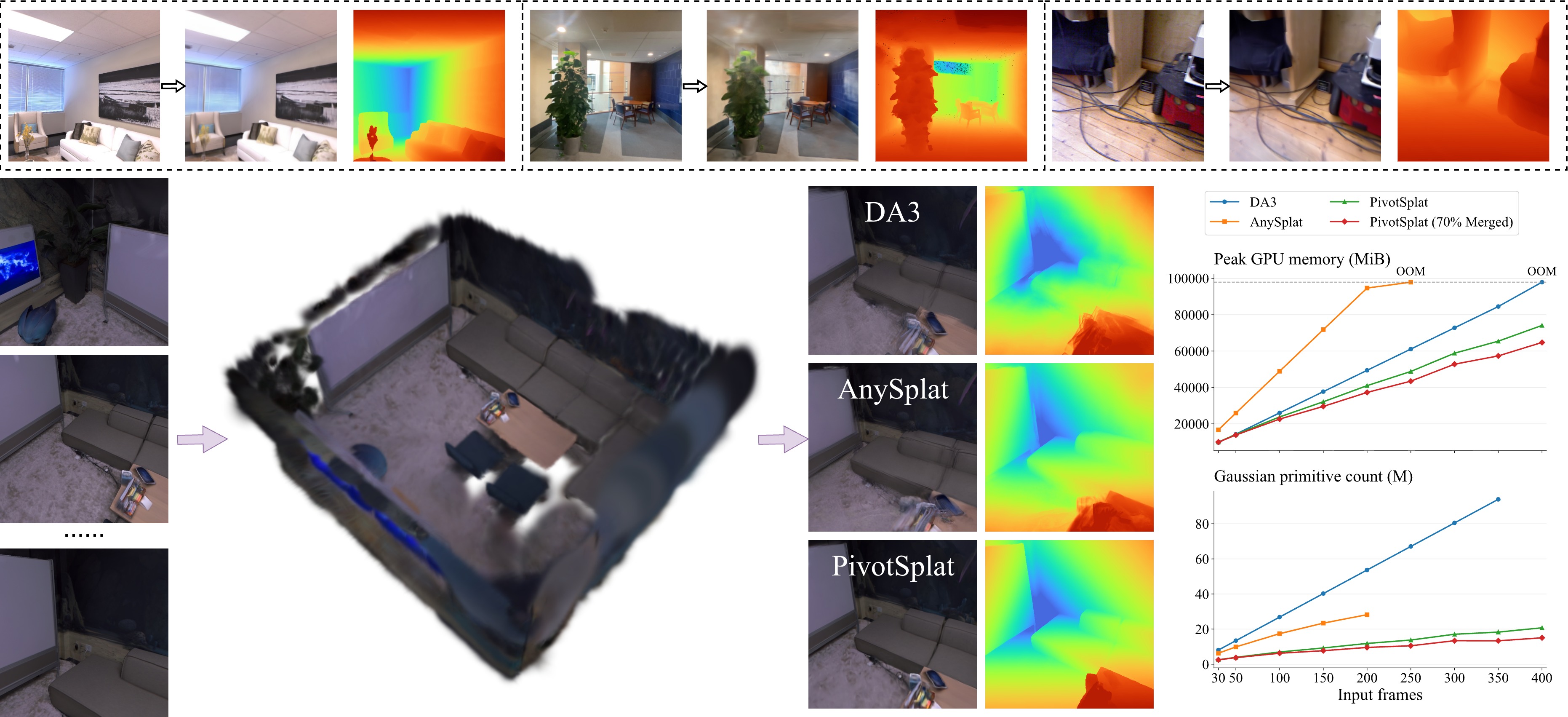}
  \caption{\textbf{PivotSplat}, a feed-forward 3DGS method for dense-view inputs. Given an arbitrary number of uncalibrated images, it directly predicts a geometrically accurate 3DGS scene. With a frozen VFM backbone, PivotSplat achieves state-of-the-art RGB-D synthesis performance while effectively controlling the number of Gaussian primitives and memory consumption.}
  \label{fig:teaser}
\end{teaserfigure}


\maketitle

\section{Introduction}

Reconstructing 3D scenes from multiple images and synthesizing novel views are longstanding problems in computer vision and graphics.
3D Gaussian Splatting (3DGS)~\cite{3dgs} has become a widely used scene representation that models scenes with explicit 3D Gaussian primitives and synthesizes novel views in real time. It relies on accurate camera poses and initialization from a sparse point cloud, followed by per-scene optimization that takes tens of minutes.
3D visual foundation models (VFMs)~\cite{wang2025vggt,da3} learn strong geometric priors from large-scale data. They jointly predict 3D attributes from an arbitrary number of uncalibrated images in a single forward pass. 
Feed-forward 3DGS methods reconstruct scenes by directly regressing Gaussian primitive parameters from input images. Early methods assumed known camera parameters~\cite{charatan2024pixelsplat}. Recent methods extend feed-forward 3DGS to unposed inputs~\cite{jiang2025anysplat}.

Existing feed-forward 3DGS methods face substantial challenges when processing dense input views. The most common approach predicts Gaussian primitives for each pixel~\cite{ye2026yonosplat,da3}. Cross-view inconsistencies can misalign overlapping Gaussians, causing rendering artifacts. The primitive count scales linearly with the number of input views, increasing computational and storage costs.
Other methods represent scenes with a fixed number of Gaussian primitives~\cite{itkin2026globalsplat,li2026querysplat}, which makes it difficult to accommodate scenes of varying sizes, yielding blurrier renderings and less accurate geometry.

We introduce PivotSplat, a geometrically accurate feed-forward 3DGS method for dense input views. PivotSplat uses a frozen 3D foundation model to predict depth and camera parameters, then unprojects estimates into world coordinates, yielding 3D tokens. 
The training-free, similarity-based merging strategy first selects representative pivot tokens within each voxel. It then ranks redundant tokens using scores that combine spatial distance and feature similarity, and merges them into the corresponding pivot tokens. As a result, the number of Gaussian primitives grows nonlinearly and adapts to scene complexity. 
PivotSplat uses a two-stage Gaussian decoder that separates geometry and appearance prediction. The geometry decoder predicts the positions, scales, and rotations of Gaussian primitives through multiple layers of global self-attention with 3D rotary positional embeddings. The appearance decoder incorporates geometry tokens to predict opacities and spherical harmonic coefficients. Within each stage, the decoder shares weights across layers to reduce the parameter count and uses layer-index embeddings to support adjustable layer counts at inference. During training, PivotSplat replaces \(\alpha\)-blending with an equivalent stochastic solid volume rendering formulation to improve depth accuracy and strengthen geometric supervision.

Our main contributions are as follows.
\begin{itemize}
    \item We introduce PivotSplat, a feed-forward 3DGS framework that reconstructs geometrically accurate 3DGS scenes from dense unposed images in a single forward pass.
    \item We design a training-free, similarity-based 3D token merging strategy that combines feature similarity and spatial distance to aggregate redundant tokens, which substantially reduces decoder attention computation and the number of Gaussian primitives while preserving reconstruction accuracy.
    \item We design a Gaussian decoder that separates geometry/appearance prediction and shares weights across layers within each stage to reduce the parameter count and support adjustable layer counts. Stochastic solid volume rendering strengthens geometric supervision.
    \item Experiments on Replica, TUM, and DL3DV show that PivotSplat substantially outperforms existing state-of-the-art (SOTA) methods in RGB-D view synthesis across different input view settings.
\end{itemize}

\section{Related Work}

\subsection{3D Scene Representations}

Conventional 3D scene representations include point clouds~\cite{qi2017pointnet}, meshes~\cite{wang2018pixel2mesh} and voxels~\cite{r2n2}.
Advances in differentiable rendering have driven the development of radiance field representations. Neural Radiance Fields (NeRF)~\cite{mildenhall2021nerf} represent scene opacity and color with an implicit neural field and synthesize high-quality novel views by volume rendering, although dense sampling along camera rays limits efficiency. 3DGS~\cite{kerbl20233d} represents a scene as explicit anisotropic 3D Gaussian primitives and synthesizes novel views efficiently through differentiable rasterization and $\alpha$-blending. As standard 3DGS relies primarily on RGB losses, the recovered geometry can be inaccurate, and depth rendering based on $\alpha$-blending can blur depth. Some methods~\cite{Huang2DGS2024,GaussianSurfels} constrain the shape of primitives and regularize rendered depth to better align the primitives with scene surfaces. Other approaches~\cite{chen2024pgsr, zhang2026radegs} compute the depth of ray intersections with primitives to obtain unbiased depth. Miller et al.~\cite{miller2024objectsasvolumes} model opaque objects as stochastic solids. Subsequent work~\cite{gggs,gaussianwrapping} establishes an equivalence between 3DGS and stochastic solids, allowing more accurate median depth estimation with stochastic solid volume rendering.

\subsection{Visual Foundation Models}

Conventional reconstruction typically follows a multistage pipeline that includes feature matching, camera pose estimation, sparse reconstruction~\cite{colmapsfm}, and dense reconstruction~\cite{colmapmvs}.
DUSt3R~\cite{wang2024dust3r} directly regresses point maps from image pairs in an end-to-end model.
To avoid the global alignment step, subsequent work~\cite{yang2025fast3r,CUT3R} handles multi-view inputs through joint parallel processing or recurrent state updates. VGGT~\cite{wang2025vggt} uses a large Transformer that alternates between per-view and global self-attention and employs separate prediction heads to estimate camera parameters, depth maps, point maps, and point tracks. $\pi^3$~\cite{wang2025pi3} uses a permutation-equivariant architecture to make reconstruction insensitive to input view order and improve accuracy. Extensions for long sequences~\cite{streamVGGT,deng2025vggtlong} use causal attention and chunked processing to support streaming inputs and mitigate the $O(n^2)$ computational cost. Other methods~\cite{shen2025fastvggt,wang2026httm} accelerate inference without additional training by merging redundant tokens across views based on feature similarity.

\subsection{Feed-Forward 3D Gaussian Splatting}

Feed-forward 3DGS methods trained on large-scale data predict Gaussian primitive parameters directly from input images, avoiding costly per-scene optimization. pixelSplat~\cite{charatan2024pixelsplat} and subsequent methods~\cite{chen2024mvsplat,xu2025depthsplat} predict Gaussian scenes from image pairs with known camera parameters. Other methods~\cite{noposplat,smart2024splatt3r} predict Gaussian primitives directly from unposed inputs. YoNoSplat~\cite{ye2026yonosplat} and DA3~\cite{da3} add pixel-aligned Gaussian prediction heads to VFM backbones to handle unposed multi-view inputs. AnySplat~\cite{jiang2025anysplat} further applies differentiable voxelization to merge pixel-aligned predictions into a compact representation.

As most of these methods use pixel-aligned prediction, the number of predicted primitives grows linearly with the number of input views. With dense input views, this produces redundant Gaussians and overlapping artifacts, while increasing computation and storage costs. VolSplat~\cite{wang2026volsplat} addresses this issue by predicting voxel-aligned Gaussians that fuse observations across views. F4Splat~\cite{f4splat} adaptively allocates Gaussian primitives through feed-forward densification. These methods reduce the number of output primitives, but their backbones remain computationally costly for dense inputs. Other works~\cite{itkin2026globalsplat,li2026querysplat} use a fixed number of primitives independent of the number of input views. A fixed representation capacity struggles to accommodate varying scene sizes and complexity, which can result in blurrier renderings and less accurate geometry.

PivotSplat adaptively merges redundant multi-view tokens in 3D, allowing the primitive count to scale with scene content. Its geometry--appearance decoupled Gaussian decoder and supervision through stochastic solid volume rendering achieve SOTA novel view synthesis and geometric accuracy while controlling the number of primitives.

\section{Method}
\label{sec:method}

\begin{figure*}[!h]
    \centering
    \includegraphics[width=\textwidth]{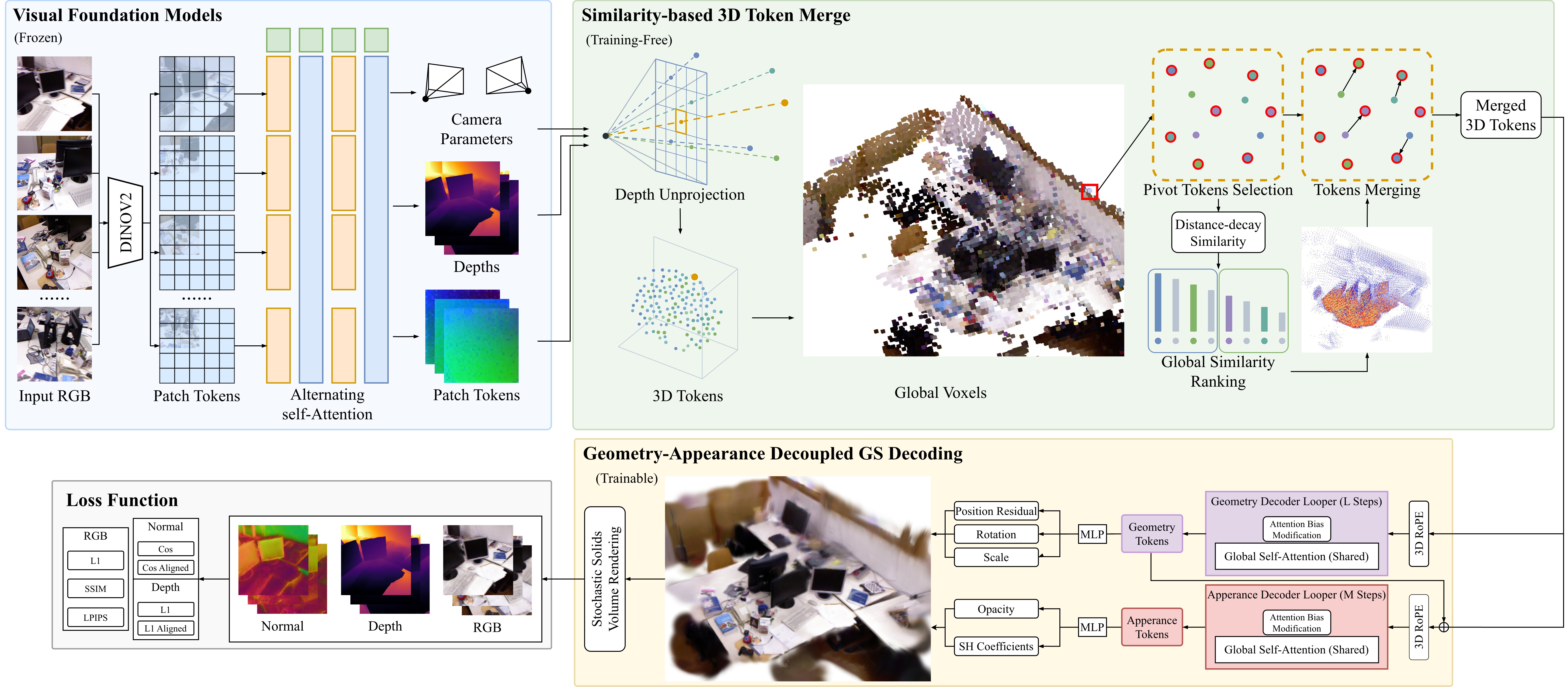}
    \caption{Overview of \textbf{PivotSplat}. Predictions of a frozen VFM from dense uncalibrated images are used to unproject patch tokens into 3D. Redundant tokens are merged into selected pivot tokens, and the remaining non-pivot tokens are retained as buffer tokens. A geometry-appearance decoupled decoder predicts Gaussian parameters from the resulting tokens. Stochastic solid volume rendering provides RGB, depth, and normal supervision during training.}
    \vspace{-2mm}
    \Description{The pipeline proceeds from multi-view images through a frozen visual foundation model and 3D token merging to geometry and appearance decoding. The predicted Gaussians are rendered for training supervision.}
    \label{fig:pipeline}
\end{figure*}

Given $N$ uncalibrated images $\{I_i\}_{i=1}^{N}$, PivotSplat predicts a geometrically accurate 3DGS in a single forward pass. As shown in \autoref{fig:pipeline}, we unproject patch tokens into 3D using a frozen VFM, merge redundant tokens within voxels, and decode Gaussian geometry and appearance under stochastic solid volume rendering supervision.

\subsection{Preliminaries}

3D Gaussian Splatting (3DGS)~\cite{kerbl20233d} represents the scene as a set of anisotropic 3D Gaussians. Each Gaussian has a center $\symbf{\mu}\in\mathbb{R}^{3}$, a scale $\mathbf{s}\in\mathbb{R}^{3}$, a rotation quaternion $\mathbf{q}\in\mathbb{R}^{4}$, an opacity $o\in[0,1]$, and spherical harmonic (SH) coefficients $\mathbf{h}\in\mathbb{R}^{27}$. The covariance is $\symbf{\Sigma}=\mathbf{R}\mathbf{S}\mathbf{S}^{\top}\mathbf{R}^{\top}$, where $\mathbf{R}$ is the rotation matrix corresponding to $\mathbf{q}$ and $\mathbf{S}=\operatorname{diag}(\mathbf{s})$. Projecting Gaussian $i$ onto the image plane gives a 2D center $\symbf{\mu}'_i$ and covariance $\symbf{\Sigma}'_i$, where the contribution at pixel $\mathbf{u}$ is shown in \autoref{eqn:gs_alpha}.
\begin{equation}
    \label{eqn:gs_alpha}
    \begin{aligned}
    G_i(\mathbf{u})&=\exp\!\left[-\tfrac12(\mathbf{u}-\symbf{\mu}'_i)^{\top}
    (\symbf{\Sigma}'_i)^{-1}(\mathbf{u}-\symbf{\mu}'_i)\right]\\
    \alpha_i(\mathbf{u})&=o_i\,G_i(\mathbf{u})
    \end{aligned}
\end{equation}
The pixel color is obtained by $\alpha$-blending over depth-sorted Gaussians, as shown in \autoref{eqn:gs_ablending}, where $M$ is the Gaussians along the ray and $\mathbf{c}_i$ is the view-dependent color based on the SH coefficients
\begin{equation}
    \label{eqn:gs_ablending}
    \mathbf{C}(\mathbf{u})=\sum_{i=1}^{M}\mathbf{c}_i\,\alpha_i(\mathbf{u})
    \prod_{j=1}^{i-1}\bigl(1-\alpha_j(\mathbf{u})\bigr)
\end{equation}

VFMs such as VGGT~\cite{wang2025vggt} infer multi-view geometry in a single forward pass. VGGT encodes the images as patch tokens and applies alternating per-view and global self-attention $\mathcal{A}$. Prediction heads $\mathcal{H}$ then estimate camera parameters $\mathbf{g}_i$, depth maps $D_i$, and point maps $P_i$.

\subsection{Similarity-Based 3D Token Merging}
\label{sec:merge}

\paragraph{3D token construction.}
We use DA3-GIANT~\cite{da3} as frozen VFM backbone, using DINOv2~\cite{oquab2024tmlr-dinov2} to extract patch tokens $\{\mathbf{T}_i^{\mathrm{patch}}\}_{i=1}^{N}$ from input images. The first 12 layers apply per-view self-attention. The later 28 layers incorporate a camera token $\mathbf{T}_i^{\mathrm{cam}}$ for each view and alternate between per-view and global self-attention. A DPT head~\cite{dpt} predicts each depth map $D_i$, and a separate MLP predicts the camera parameters $\mathbf{g}_i$, including the pose $[\mathbf{R}_i\,|\,\mathbf{t}_i]$ and field of view $f_i$.

Using $D_i$ and $\mathbf{g}_i$, we unproject each patch center $\mathbf{u}_j$ into world coordinates. Each resulting 3D token $\mathbf{T}_j^{\mathrm{3D}}$ pairs a patch feature $\mathbf{T}_j^{\mathrm{patch}}$ with a 3D point $\mathbf{p}_j$. We use the predicted depth confidence $C_i^D(\mathbf{u}_j)$ as the token confidence $w_j$ and record the center pixel's RGB value for appearance decoding.

\begin{figure}[!h]
    \centering
    \includegraphics[width=0.49\textwidth]{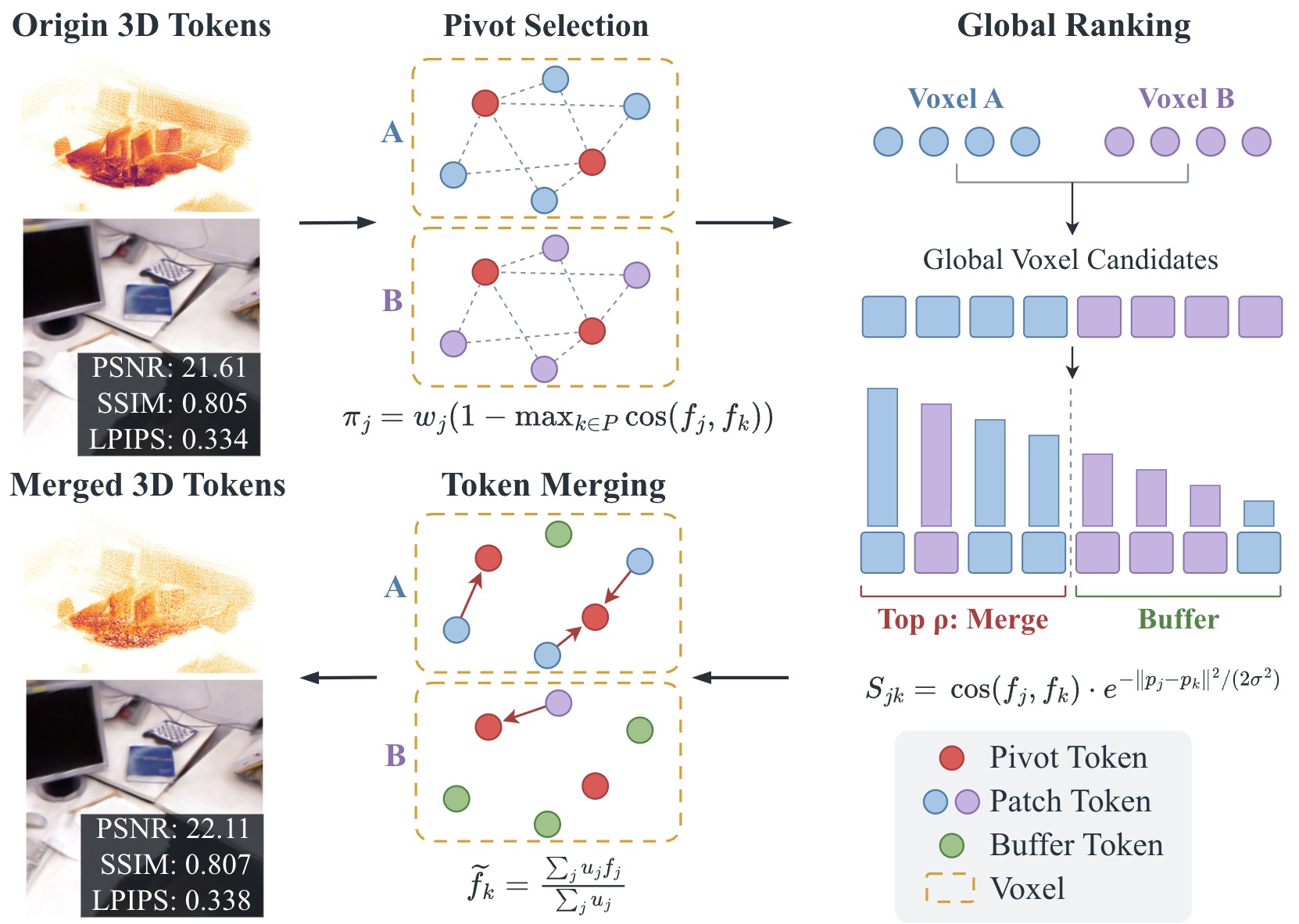}
    \vspace{-2mm}
    \caption{Similarity-based 3D token merging.}
    \vspace{-5mm}
    \Description{Three-dimensional tokens are assigned to voxels. Redundant observations are merged into pivot tokens, and the remaining observations are retained as buffer tokens.}
    \label{fig:tokenmerge}
\end{figure}

\paragraph{Pivot selection.}

Overlapping views produce redundant 3D tokens.
As shown in \autoref{fig:tokenmerge}, we partition 3D tokens into voxels of size $s$ (default $0.2\,\mathrm{m}$). Within each voxel $\mathcal{V}$, we select $K$ pivots (default $8$) with confidence-weighted farthest-point sampling in feature space. Starting with the highest-confidence token, we iteratively add the token maximizing $\pi_j$ as shown in \autoref{eqn:pivot_fps} to the pivot set $\mathcal{P}$.

\begin{equation}
    \label{eqn:pivot_fps}
    \begin{aligned}
    \pi_j = w_j\!\left(1-\max_{k\in\mathcal{P}}
    \cos\!\left(\mathbf{T}_j^{\mathrm{patch}},\mathbf{T}_k^{\mathrm{patch}}\right)\right), \quad j\in\mathcal{V}\setminus\mathcal{P}
    \end{aligned}
\end{equation}

\paragraph{Token merging.}
For each non-pivot token $j$, we score its similarity to each pivot $k$ in the same voxel by combining cosine similarity with a Gaussian spatial weight, as shown in \autoref{eqn:merge_sim}.
\begin{equation}
    \label{eqn:merge_sim}
    \begin{aligned}
    \bar S_j = \frac{1}{K}\sum_{k\in\mathcal{P}} S_{jk} = \frac{1}{K}\sum_{k\in\mathcal{P}}\!\cos\!\left(\mathbf{T}_j^{\mathrm{patch}},
        \mathbf{T}_k^{\mathrm{patch}}\right)\times\exp\!\left(-\frac{\|\mathbf{p}_j-\mathbf{p}_k\|_2^2}{2\sigma^2}\right)
    \end{aligned}
\end{equation}
We set the distance attenuation coefficient to $\sigma=0.02$ by default, and rank non-pivot tokens across the global scene by $\bar S_j$ and merge the top fraction $\rho$ into their highest-scoring pivots (default $\rho=50\%$). The remaining tokens are retained as buffer tokens $\mathbf{T}^{\mathrm{buffer}}$.

The set $\mathcal{M}_k$ includes pivot $k$ and all tokens assigned to it. The pivot feature is merged by weighted average, as shown in \autoref{eqn:merge_pool}.
\begin{equation}
    \label{eqn:merge_pool}
    \begin{aligned}
    \widetilde{\mathbf{T}}_k^{\mathrm{pivot}}
    =\frac{\sum_{j\in\mathcal{M}_k}u_j\,\mathbf{T}_j^{\mathrm{patch}}}
    {\sum_{j\in\mathcal{M}_k}u_j},
    \quad u_j =
    \begin{cases}
        w_j, & j=k\\
        w_j\exp(S_{jk}-1), & j\ne k
    \end{cases}
    \end{aligned}
\end{equation}
Colors are pooled using the same weights, while the pivot retains its original position $\mathbf{p}_k$.
 
To correct the attention weights after token merging, the decoder adds a bias of $\log n_k$ to the logit before softmax, as shown in \autoref{eqn:prop_attn}, where $n_k$ is the number of original tokens merged. 
\begin{equation}
    \label{eqn:prop_attn}
    \operatorname{Attn}(\mathbf{Q},\mathbf{K},\mathbf{V})
    =\operatorname{softmax}\!\left(
        \frac{\mathbf{Q}\mathbf{K}^{\top}}{\sqrt{d}}+\log\mathbf{n}
    \right)\mathbf{V}
\end{equation}

\subsection{Geometry and Appearance Decoding}
\label{sec:decode}
The two-stage decoder operates on
$\mathbf{T}^{\mathrm{dec}}=[\widetilde{\mathbf{T}}^{\mathrm{pivot}},\mathbf{T}^{\mathrm{buffer}}]$
using global self-attention with 3D RoPE~\cite{rope}. Gaussian centers and SH coefficients are predicted as residuals from token positions and colors, respectively.


\paragraph{Geometry decoder}

The geometry decoder aggregates scene information through repeated Transformer blocks to $\mathbf{T}^{\mathrm{dec}}$. The attention and feed-forward network (FFN) weights are shared across iterations. A shared MLP maps the layer-index embedding $\symbf{\tau}_{\ell}$ to channel-wise gates for the residual updates of the attention and FFN sublayers, as shown in \autoref{eqn:geo_decoder_recurrence}.
\begin{equation}
    \label{eqn:geo_decoder_recurrence}
    \begin{aligned}
    \mathbf{T}^{\ell+1}
    =\mathcal{L}_{\mathrm{ffn}}\!\left(
        \mathcal{L}_{\mathrm{attn}}\!\left(\mathbf{T}^{\ell};\symbf{\tau}_{\ell}\right);
        \symbf{\tau}_{\ell}\right),\quad
    \hspace{3em}\ell=0,\ldots,L-1.
    \end{aligned}
\end{equation}
We initialize $\mathbf{T}^{0}=\mathbf{T}^{\mathrm{dec}}$ and take $\mathbf{T}^{\mathrm{geo}}=\mathbf{T}^{L}$, with $L=12$ by default at inference.

An MLP predicts $G$ sets of Gaussian geometry parameters per token (default $G=64$). For token $i$ and primitive $g$, these parameters are a center offset $\symbf{\delta}_{ig}$, a scale $\mathbf{s}_{ig}$, and a rotation quaternion $\mathbf{q}_{ig}$. We use scaled sigmoid functions to bound the center offsets and scales to $[-s,s]$ and $[0,2s]$.

\paragraph{Appearance decoder}

The appearance decoder takes $\mathbf{T}^{\mathrm{dec}}+\mathbf{T}^{\mathrm{geo}}$ as input, combining the original token features with the scene information gathered by the geometry decoder. It uses the same weight-sharing and layer-index conditioning scheme with its own weights and 6 iterations by default. An MLP predicts the opacity $o_{ig}$ and SH coefficient residuals $\Delta\mathbf{h}_{ig}\in\mathbb{R}^{27}$ for each Gaussian primitive. 
Geometry and appearance predictions are paired by primitive index $g$, yielding $G$ Gaussians per token.

\subsection{Training}

\subsubsection{Stochastic solid volume rendering}

Standard 3DGS can leave holes and blur depth through $\alpha$-blending. We use the stochastic solid formulation~\cite{miller2024objectsasvolumes} to render depth for geometric supervision. Following the equivalence derived in~\cite{gggs}, we associate each Gaussian $i$ with a stochastic solid which has vacancy probability $v_i(\mathbf{x})$ as shown in \autoref{eqn:gggs_dengjia}.
\begin{equation}
    \label{eqn:gggs_dengjia}
    \begin{aligned}
    a_i(\mathbf{x})&=o_i\exp\!\left[-\tfrac12(\mathbf{x}-\symbf{\mu}_i)^{\top}
        \symbf{\Sigma}_i^{-1}(\mathbf{x}-\symbf{\mu}_i)\right],\\
    v_i(\mathbf{x})&=\sqrt{1-a_i(\mathbf{x})}
    \end{aligned}
\end{equation}
Along a camera ray $\mathbf{x}(t)=\mathbf{x}_0+t\symbf{\omega}$, the color $\mathbf{C}_i$ can be rendered as shown in \autoref{eqn:gggs_volrender}.
\begin{equation}
    \label{eqn:gggs_volrender}
    \begin{gathered}
      \mathbf{C}_i=\int_0^{t_{\mathrm{f}}}
        T_i(t)\sigma_i(t)\mathbf{c}_i\,\mathrm{d}t\\
    \sigma_i(t)=\left|\symbf{\omega}^{\top}\nabla_{\mathbf{x}}
        \log v_i(\mathbf{x}(t))\right| \quad
    T_i(t)=\exp\!\left[-\int_0^t\sigma_i(\xi)\,\mathrm{d}\xi\right]
    \end{gathered}
\end{equation}
To render depth, we use a fixed number of bisection steps to find the first point where the ray transmittance $T(t)$ reaches $0.5$ as the pixel's median depth $t_{\mathrm{med}}(\mathbf{u})$. Implicit differentiation of $T(t_{\mathrm{med}};\symbf{\theta})=0.5$ gives the gradient with respect to the Gaussian parameters $\symbf{\theta}_i$\cite{gggs}, as shown in \autoref{eqn:gggs_depth_backward}.
\begin{equation}
    \label{eqn:gggs_depth_backward}
    \begin{aligned}
    \frac{\partial\mathcal{L}_{\mathrm{D}}}{\partial t_{\mathrm{med}}}
    \frac{\partial t_{\mathrm{med}}}{\partial\symbf{\theta}_i}
    &=-\frac{\partial\mathcal{L}_{\mathrm{D}}}{\partial t_{\mathrm{med}}}
      \left.\frac{\partial T/\partial\symbf{\theta}_i}{\partial T/\partial t}
      \right|_{t=t_{\mathrm{med}}}
    \end{aligned}
\end{equation}

\subsubsection{Training setup}

We keep the pretrained DA3-GIANT backbone~\cite{da3} frozen, which has 1.1909B parameters, and PivotSplat adds 112.6M parameters, primarily in the GS decoders. During training, we randomly sample the geometry and appearance decoder depths from $[6,12]$ and $[3,6]$, and use fixed depths at inference. PivotSplat is trained for 300,000 iterations with AdamW, a learning rate of $8\times10^{-5}$ and cosine annealing. Each iteration samples 3--18 images resized to $244\times448$. Training takes approximately 60 GPU-hours with 2 NVIDIA RTX PRO 6000 GPUs.

\subsubsection{Datasets}

PivotSplat is trained on ScanNet++~\cite{yeshwanth2023scannet++}, DL3DV~\cite{ling2024dl3dv}, and Infinite~\cite{Infinite}, using disjoint training and evaluation splits. The training data comprise 6,810,309 images across 12,419 indoor and outdoor, real and synthetic sequential captures. We select a temporal window at a fixed sampling interval and randomly sample input and supervision frames from the window. ScanNet++ and Infinite provide RGB-D data, while DL3DV provides RGB data.

\subsubsection{Loss functions}

We supervise rendered RGB with a weighted combination of $L_1$, D-SSIM, and LPIPS losses. 
The depth alignment loss $\mathcal{L}^{\mathrm{a}}_{\mathrm{D}}$ measures the $L_1$ error between rendered depth and depth predicted by the frozen backbone. When ground-truth depth is available, $\mathcal{L}^{\mathrm{gt}}_{\mathrm{D}}$ measures the $L_1$ error over valid pixels. 
The normal alignment loss $\mathcal{L}^{\mathrm{a}}_{\mathrm{N}}$ measures cosine distance between rendered normals and normals computed from the backbone depth predictions. A corresponding ground-truth normal loss $\mathcal{L}^{\mathrm{gt}}_{\mathrm{N}}$ compares rendered normals with normals computed from ground-truth depth where available. We also use $\mathcal{L}^{\mathrm{ren}}_{\mathrm{N}}$~\cite{Huang2DGS2024} to enforce consistency between rendered normals and normals computed from rendered depth.
Following F4Splat~\cite{f4splat}, we supervise both the input views and 4 novel views. 
We align target poses using two adjacent input frames, scaling translation by the predicted-to-ground-truth baseline ratio and transferring relative rotation from the nearest reference. Intrinsics are also corrected using the mean predicted-to-ground-truth parameter ratios.

The total loss is shown in \autoref{eqn:total_training_loss}.
\begin{equation}
    \label{eqn:total_training_loss}
    \begin{aligned}
    \mathcal{L}
    &=\mathcal{L}_{\mathrm{GS},\mathrm{in}}
       +0.4\,\mathcal{L}_{\mathrm{GS},\mathrm{novel}}\\
    \mathcal{L}_{\mathrm{GS}}
    &=\mathcal{L}_{\mathrm{R}}
       +2.5\,\mathcal{L}^{\mathrm{gt}}_{\mathrm{D}}
       +0.02\,\mathcal{L}^{\mathrm{ren}}_{\mathrm{N}}+2.5\,\mathcal{L}^{\mathrm{a}}_{\mathrm{D}}
       +0.02\,\mathcal{L}^{\mathrm{a}}_{\mathrm{N}}+0.02\,\mathcal{L}^{\mathrm{gt}}_{\mathrm{N}}\\
    \mathcal{L}_{\mathrm{R}}
    &=0.7\,\mathcal{L}_{1}
       +0.3\,\mathcal{L}_{\mathrm{DSSIM}}
       +0.05\,\mathcal{L}_{\mathrm{LPIPS}}
    \end{aligned}
\end{equation}

\section{Experiments}
\label{sec:experiments}

\begin{table*}[!h]
    \centering
    \caption{RGB synthesis on Replica, TUM, and DL3DV with 50, 100, or 200 input views. }
    \vspace{-2mm}
    \label{tab:rgb_view_synthesis}
    \setlength{\tabcolsep}{3pt}
    \begin{adjustbox}{max width=\linewidth}
    \renewcommand{\arraystretch}{0.82}
    \begin{tabular}{@{}l*{12}{c}@{}}
        \toprule
        \multirow{2}{*}{Method} & \multicolumn{4}{c}{50 Views} & \multicolumn{4}{c}{100 Views} & \multicolumn{4}{c}{200 Views} \\
        \cmidrule(lr){2-5}\cmidrule(lr){6-9}\cmidrule(l){10-13}
        & PSNR $\uparrow$ & SSIM $\uparrow$ & LPIPS $\downarrow$ & Count
        & PSNR $\uparrow$ & SSIM $\uparrow$ & LPIPS $\downarrow$ & Count
        & PSNR $\uparrow$ & SSIM $\uparrow$ & LPIPS $\downarrow$ & Count \\
        \midrule
        \multicolumn{13}{@{}l}{\textbf{Replica}} \\
        VolSplat          & 25.17 & 0.830 & 0.310 & 32.76  & 24.79 & 0.817 & 0.318 & 65.50  & 24.07 & 0.779 & 0.370 & 130.97 \\
        DepthSplat        & 15.90 & 0.680 & 0.523 & 32.77  & 16.20 & 0.664 & 0.531 & 65.54  & 15.14 & 0.600 & 0.579 & 131.07 \\
        GlobalSplat       & 19.82 & 0.719 & 0.506 & 0.16   & 19.89 & 0.720 & 0.508 & 0.16   & 19.93 & 0.721 & 0.507 & 0.16 \\
        \midrule
        AnySplat          & 22.09 & 0.775 & 0.325 & 97.82  & 21.66 & 0.762 & 0.347 & 170.99 & 21.19 & 0.756 & 0.362 & 280.06 \\
        YoNoSplat         & 23.08 & 0.795 & 0.351 & 25.09  & 23.25 & 0.790 & 0.357 & 50.18  & 22.87 & 0.786 & 0.365 & 100.35 \\
        DA3               & 22.04 & 0.764 & 0.336 & 134.16 & \textit{27.49} & 0.842 & \textbf{0.181} & 268.32 & 26.75 & 0.830 & \textbf{0.197} & 536.65 \\
        QuerySplat        & \textit{27.62} & \textit{0.857} & \textit{0.318} & 5.24   & 27.48 & \textit{0.855} & 0.321 & 5.24   & \textit{27.28} & \textit{0.853} & 0.324 & 5.24 \\
        PivotSplat        & \underline{28.35} & \underline{0.864} & \underline{0.265} & 38.39  & \underline{28.32} & \underline{0.863} & \textit{0.270} & 67.48  & \underline{28.26} & \underline{0.862} & \textit{0.277} & 118.21 \\
        PivotSplat (Full) & \textbf{28.85} & \textbf{0.868} & \textbf{0.257} & 43.81  & \textbf{28.82} & \textbf{0.868} & \underline{0.258} & 87.62  & \textbf{28.46} & \textbf{0.865} & \underline{0.264} & 175.23 \\
        \midrule
        \multicolumn{13}{@{}l}{\textbf{TUM}} \\
        VolSplat          & 13.16 & 0.465 & 0.597 & 32.72  & 12.98 & 0.453 & 0.603 & 65.37  & 12.79 & 0.445 & 0.612 & 130.55 \\
        DepthSplat        & 12.49 & 0.486 & 0.576 & 32.77  & 12.03 & 0.453 & 0.602 & 65.54  & 12.11 & 0.441 & 0.611 & 131.07 \\
        GlobalSplat       & 15.50 & 0.568 & 0.599 & 0.16   & 15.56 & 0.570 & 0.600 & 0.16   & 15.63 & 0.574 & 0.597 & 0.16 \\
        \midrule
        AnySplat          & 17.44 & 0.649 & \textit{0.412} & 69.47  & 17.13 & 0.632 & \textit{0.430} & 117.04 & 16.88 & 0.623 & \textit{0.440} & 189.14 \\
        YoNoSplat         & 14.56 & 0.535 & 0.535 & 25.09  & 14.50 & 0.534 & 0.534 & 50.18  & 14.34 & 0.532 & 0.536 & 100.35 \\
        DA3               & 15.48 & 0.573 & 0.528 & 134.16 & 15.21 & 0.572 & 0.535 & 268.32 & 14.76 & 0.558 & 0.555 & 536.65 \\
        QuerySplat        & \textit{18.11} & \textit{0.660} & 0.474 & 5.24   & \textit{17.94} & \textit{0.655} & 0.478 & 5.24   & \textit{17.92} & \textit{0.655} & 0.481 & 5.24 \\
        PivotSplat        & \underline{20.04} & \underline{0.720} & \underline{0.405} & 35.84  & \underline{19.63} & \underline{0.711} & \underline{0.416} & 65.37  & \underline{19.97} & \underline{0.723} & \underline{0.410} & 121.63 \\
        PivotSplat (Full) & \textbf{20.22} & \textbf{0.730} & \textbf{0.388} & 43.81  & \textbf{19.95} & \textbf{0.726} & \textbf{0.390} & 87.62  & \textbf{20.10} & \textbf{0.733} & \textbf{0.385} & 175.23 \\
        \midrule
        \multicolumn{13}{@{}l}{\textbf{DL3DV}} \\
        VolSplat          & 14.17 & 0.469 & 0.609 & 32.77  & 13.88 & 0.460 & 0.620 & 65.52  & 13.95 & 0.446 & 0.610 & 130.99 \\
        DepthSplat        & 12.75 & 0.470 & 0.603 & 32.77  & 12.09 & 0.415 & 0.649 & 65.54  & 11.80 & 0.377 & 0.669 & 131.07 \\
        GlobalSplat       & 14.23 & 0.483 & 0.652 & 0.16   & 14.19 & 0.481 & 0.653 & 0.16   & 14.22 & 0.482 & 0.654 & 0.16 \\
        \midrule
        AnySplat          & 17.08 & 0.576 & \textit{0.428} & 77.75  & 16.68 & 0.550 & 0.453 & 141.45 & 16.43 & 0.537 & 0.470 & 250.27 \\
        YoNoSplat         & 16.49 & 0.544 & 0.518 & 25.09  & 16.22 & 0.530 & 0.536 & 50.18  & 15.80 & 0.522 & 0.549 & 100.35 \\
        DA3               & 12.98 & 0.469 & 0.651 & 134.16 & 12.91 & 0.467 & 0.656 & 268.32 & 12.40 & 0.460 & 0.685 & 536.65 \\
        QuerySplat        & \textit{19.33} & \textit{0.620} & 0.443 & 5.24   & \textit{19.21} & \textit{0.616} & \textit{0.447} & 5.24   & \textit{19.07} & \textit{0.612} & \textit{0.451} & 5.24 \\
        PivotSplat        & \underline{19.83} & \underline{0.656} & \underline{0.404} & 36.10  & \underline{19.54} & \underline{0.649} & \underline{0.416} & 68.49  & \underline{19.35} & \underline{0.645} & \underline{0.427} & 127.15 \\
        PivotSplat (Full) & \textbf{20.17} & \textbf{0.671} & \textbf{0.384} & 43.81  & \textbf{19.74} & \textbf{0.661} & \textbf{0.396} & 87.62  & \textbf{19.40} & \textbf{0.652} & \textbf{0.409} & 175.23 \\
        \bottomrule
    \end{tabular}
    \end{adjustbox}

    \centering
    \caption{Depth synthesis on Replica and TUM with 50, 100, or 200 input views.}
    \vspace{-2mm}
    \label{tab:depth_view_synthesis}
    \setlength{\tabcolsep}{3pt}
    \begin{adjustbox}{max width=\linewidth}
    \renewcommand{\arraystretch}{0.82}
    \begin{tabular}{@{}l*{12}{c}@{}}
        \toprule
        \multirow{2}{*}{Method} & \multicolumn{4}{c}{50 Views} & \multicolumn{4}{c}{100 Views} & \multicolumn{4}{c}{200 Views} \\
        \cmidrule(lr){2-5}\cmidrule(lr){6-9}\cmidrule(l){10-13}
        & RMSE $\downarrow$ & AbsRel $\downarrow$ & $\delta_{1.05}\uparrow$ & $\delta_{1.10}\uparrow$
        & RMSE $\downarrow$ & AbsRel $\downarrow$ & $\delta_{1.05}\uparrow$ & $\delta_{1.10}\uparrow$
        & RMSE $\downarrow$ & AbsRel $\downarrow$ & $\delta_{1.05}\uparrow$ & $\delta_{1.10}\uparrow$ \\
        \midrule
        \multicolumn{13}{@{}l}{\textbf{Replica}} \\
        VolSplat           & 23.94 & 5.99\% & 61.32\% & 84.56\% & 23.00 & 5.73\% & 62.15\% & 85.83\% & 24.44 & 7.60\% & 48.06\% & 75.66\% \\
        DepthSplat         & 66.65 & 21.37\% & 20.76\% & 36.97\% & 65.91 & 21.23\% & 20.50\% & 37.37\% & 84.38 & 27.00\% & 13.89\% & 26.40\% \\
        GlobalSplat        & 57.83 & 19.95\% & 19.48\% & 36.05\% & 58.16 & 19.90\% & 19.95\% & 36.53\% & 57.69 & 19.82\% & 19.75\% & 36.63\% \\
        \midrule
        AnySplat           & 20.82 & 5.47\% & 65.43\% & 85.77\% & 22.43 & 5.83\% & 64.16\% & 84.70\% & 23.68 & 6.26\% & 62.36\% & 83.13\% \\
        YoNoSplat          & 25.02 & 7.92\% & 51.61\% & 74.56\% & 21.49 & 6.32\% & 61.23\% & 80.16\% & 20.90 & 6.00\% & 63.05\% & 82.08\% \\
        DA3                & 20.93 & 5.05\% & 68.59\% & 88.89\% & \textbf{6.93} & \textit{1.20\%} & \textit{97.76\%} & \textit{98.94\%} & \textit{10.44} & \textit{2.00\%} & \textit{93.11\%} & \textit{95.85\%} \\
        QuerySplat         & \textit{12.23} & \textit{3.34\%} & \textit{83.28\%} & \textit{94.78\%} & 12.44 & 3.42\% & 82.95\% & 94.64\% & 12.59 & 3.50\% & 82.14\% & 94.55\% \\
        PivotSplat         & \underline{7.57} & \underline{0.82\%} & \underline{98.78\%} & \underline{99.19\%} & \textit{7.40} & \underline{0.81\%} & \underline{98.77\%} & \underline{99.19\%} & \underline{7.51} & \underline{0.84\%} & \textbf{98.58\%} & \underline{99.08\%} \\
        PivotSplat (Full)  & \textbf{7.04} & \textbf{0.72\%} & \textbf{98.84\%} & \textbf{99.24\%} & \underline{7.06} & \textbf{0.74\%} & \textbf{98.80\%} & \textbf{99.21\%} & \textbf{7.58} & \textbf{0.82\%} & \underline{98.51\%} & \textbf{99.03\%} \\
        \midrule
        \multicolumn{13}{@{}l}{\textbf{TUM}} \\
        VolSplat           & 27.64 & 11.20\% & 37.66\% & 60.36\% & 27.46 & 11.64\% & 35.69\% & 59.60\% & 27.10 & 10.85\% & 37.31\% & 61.45\% \\
        DepthSplat         & 32.27 & 13.55\% & 30.70\% & 51.15\% & 33.16 & 14.23\% & 26.06\% & 47.81\% & 33.14 & 13.79\% & 24.23\% & 46.47\% \\
        GlobalSplat        & 34.15 & 15.35\% & 28.23\% & 48.14\% & 33.72 & 15.17\% & 27.55\% & 47.45\% & 33.31 & 14.96\% & 28.03\% & 48.19\% \\
        \midrule
        AnySplat           & \textit{18.18} & \textit{5.56\%} & 65.43\% & \textit{85.94\%} & \textit{18.23} & \textit{5.47\%} & 66.32\% & \textit{86.36\%} & \textit{18.50} & \textit{5.46\%} & 66.61\% & \textit{86.32\%} \\
        YoNoSplat          & 26.31 & 9.38\% & 48.66\% & 69.33\% & 24.26 & 8.10\% & 53.39\% & 74.30\% & 23.52 & 7.45\% & 55.92\% & 76.83\% \\
        DA3                & 20.16 & 6.38\% & \textit{67.00\%} & 83.03\% & 20.25 & 6.01\% & \textit{68.95\%} & 84.75\% & 21.36 & 6.63\% & \textit{67.07\%} & 82.41\% \\
        QuerySplat         & 25.47 & 10.00\% & 56.69\% & 76.22\% & 25.65 & 10.11\% & 56.16\% & 75.63\% & 25.72 & 10.14\% & 56.10\% & 75.48\% \\
        PivotSplat         & \underline{12.62} & \underline{2.92\%} & \textbf{89.86\%} & \underline{95.19\%} & \underline{12.85} & \underline{3.01\%} & \underline{89.12\%} & \underline{94.92\%} & \underline{13.08} & \underline{2.94\%} & \textbf{89.36\%} & \underline{95.09\%} \\
        PivotSplat (Full)  & \textbf{12.59} & \textbf{2.89\%} & \underline{89.78\%} & \textbf{95.21\%} & \textbf{12.81} & \textbf{2.94\%} & \textbf{89.19\%} & \textbf{94.96\%} & \textbf{13.00} & \textbf{2.86\%} & \underline{89.35\%} & \textbf{95.12\%} \\
        \bottomrule
    \end{tabular}
    \end{adjustbox}
\end{table*}

\subsection{RGB Synthesis}

RGB synthesis was evaluated on three datasets with 50, 100, and 200 input views. Replica~\cite{straub2019replica} provides synthetic indoor scenes, while TUM~\cite{tum} and DL3DV~\cite{ling2024dl3dv} provide real indoor and outdoor scenes. Image quality was measured using PSNR, SSIM~\cite{ssim}, and LPIPS~\cite{lpips}.
The baselines can be primarily devided into two groups. VolSplat~\cite{wang2026volsplat}, DepthSplat~\cite{xu2025depthsplat}, and GlobalSplat~\cite{itkin2026globalsplat} require known camera parameters. AnySplat~\cite{jiang2025anysplat}, YoNoSplat~\cite{ye2026yonosplat}, DA3~\cite{da3}, and QuerySplat~\cite{li2026querysplat} take only RGB images as input. PivotSplat (Full) disables 3D token merging.

\begin{figure*}[!h]
    \centering
    \includegraphics[width=\linewidth]{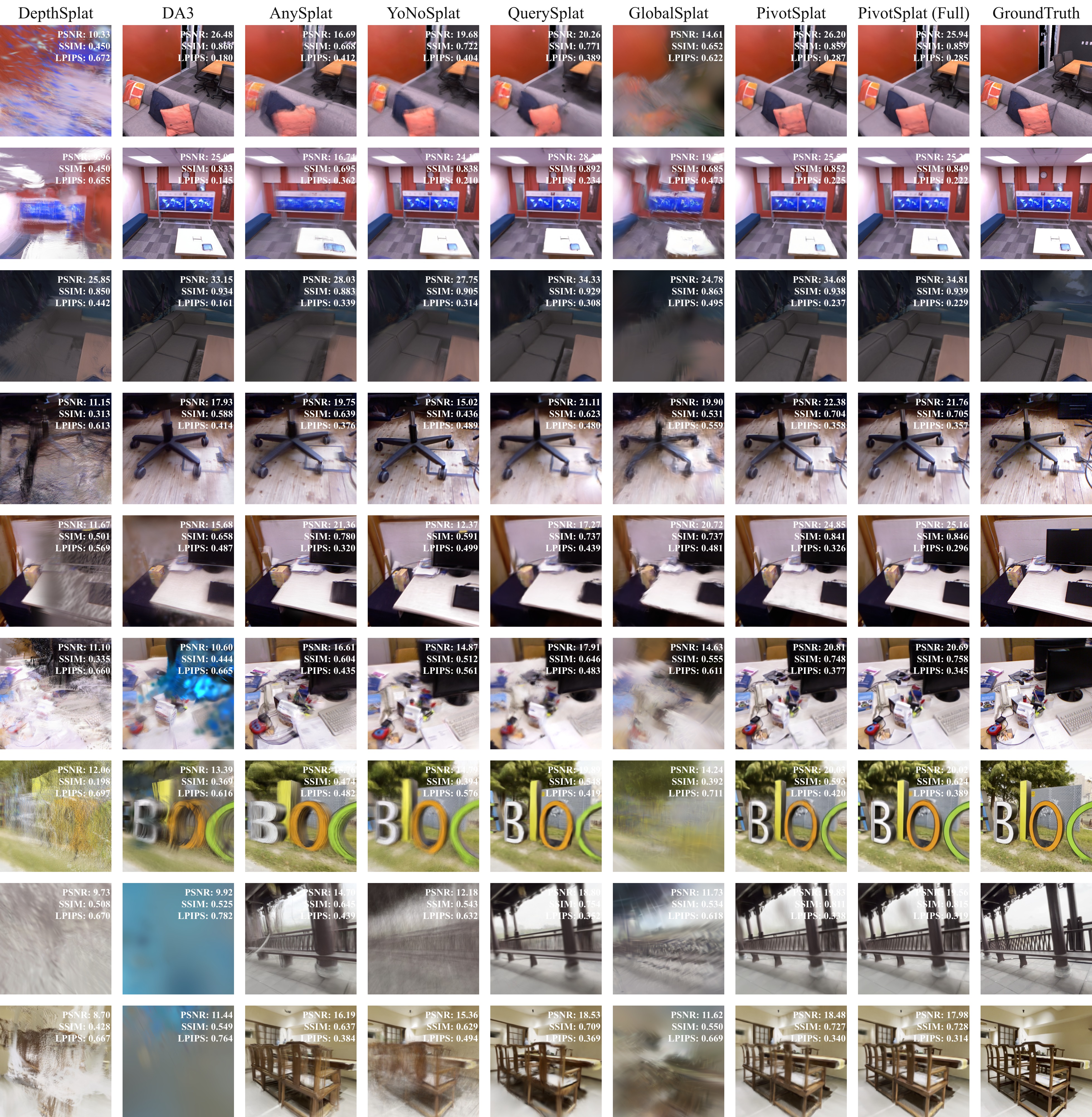}
    \caption{Qualitative comparison of RGB synthesis.}
    \Description{A grid compares RGB images rendered by different methods for the same target views.}
    \label{fig:rgb_view_synthesis}
\end{figure*}

As shown in \autoref{tab:rgb_view_synthesis} and \autoref{fig:rgb_view_synthesis}, boldface, underlining, and italics indicate the best, second-best, and third-best results. PivotSplat achieved SOTA RGB synthesis with different settings. Compared with PivotSplat (Full), it substantially reduced the Gaussian count ($10^5$), with a slight drop in accuracy.

\subsection{Depth Synthesis}

We evaluated depth synthesis on Replica and TUM with the same input view counts. We report root mean square error (RMSE), absolute relative error (AbsRel)\cite{wang2026pi4}, and threshold accuracy $\delta_n$. 
The accuracy $\delta_n$ is the fraction of valid pixels for which both the depth ratio between rendered view and ground-truth view and its reciprocal are below $n$, with $n\in\{1.05,1.10\}$.

As shown in \autoref{tab:depth_view_synthesis} and \autoref{fig:depth_view_synthesis}, PivotSplat achieved substantially better depth synthesis accuracy than the other SOTA baselines. Token merging also had little impact on depth accuracy compared with PivotSplat (Full).

\subsection{Hyperparameter Tuning}

Shared attention weights, layer-index conditioning, and the training strategy allow the number of geometry and appearance decoder iterations to vary at inference. The notation $L$--$M$ gives the iteration counts. As shown in \autoref{tab:decoder_steps} and \autoref{fig:attention_num}, increasing the number of attention layers improved geometry and appearance accuracy. Accuracy dropped substantially below $6$--$3$ iterations, with little further improvement beyond $8$--$4$. The VFM backbone took approximately 21.7\,s across settings, and Gaussian decoding took longer as the number of attention layers increased.

\subsubsection{Token merging ratio.}

\subsubsection{Decoder iterations.}
\begin{table}[h]
    \centering
    \caption{Effect of geometry and appearance decoder iteration counts on Replica and TUM with 200 input views.}
    \label{tab:decoder_steps}
    \setlength{\tabcolsep}{2pt}
    \begin{adjustbox}{max width=\linewidth}
    \begin{tabular}{@{}l*{10}{c}@{}}
        \toprule
        \multirow{2}{*}{Variant} & \multicolumn{3}{c}{RGB} & \multicolumn{4}{c}{Depth} & \multicolumn{3}{c}{Efficiency} \\
        \cmidrule(lr){2-4}\cmidrule(lr){5-8}\cmidrule(l){9-11}
        & PSNR & SSIM & LPIPS
        & RMSE & AbsRel & $\delta_{1.05}$ & $\delta_{1.10}$
        & Time & Mem & Count \\
        \midrule
        \multicolumn{11}{@{}l}{\textbf{Replica}} \\
        2-1                & 19.99 & 0.720 & 0.444 & 19.12 & 4.71\% & 86.02\% & 93.19\% & \textbf{28.71} & 40940 & 118.21 \\
        4-2                & 26.51 & 0.837 & 0.316 & 9.70 & 1.27\% & 97.20\% & 98.33\% & 33.08 & 40940 & 118.21 \\
        6-3                & 28.04 & 0.859 & 0.282 & 7.60 & 0.88\% & 98.50\% & 99.03\% & 37.70 & 40940 & 118.21 \\
        8-4                & \textbf{28.27} & 0.862 & \textbf{0.277} & \textbf{7.51} & 0.85\% & 98.57\% & 99.07\% & 42.70 & 40940 & 118.21 \\
        10-5               & 28.23 & 0.862 & 0.278 & 7.52 & 0.85\% & 98.57\% & 99.07\% & 46.77 & 40940 & 118.21 \\
        12-6               & 28.26 & \textbf{0.862} & 0.277 & 7.51 & \textbf{0.84\%} & \textbf{98.58\%} & \textbf{99.08\%} & 48.93 & 40940 & 118.21 \\
        \midrule
        \multicolumn{11}{@{}l}{\textbf{TUM}} \\
        2-1                & 13.23 & 0.526 & 0.553 & 22.13 & 8.67\% & 76.07\% & 84.70\% & \textbf{28.97} & 41534 & 121.63 \\
        4-2                & 19.10 & 0.697 & 0.443 & 13.85 & 3.10\% & 88.52\% & 94.61\% & 33.65 & 41534 & 121.63 \\
        6-3                & 19.84 & 0.720 & 0.414 & 13.12 & 2.95\% & 89.28\% & 95.06\% & 38.29 & 41534 & 121.63 \\
        8-4                & 19.95 & 0.723 & 0.411 & 13.08 & \textbf{2.94\%} & 89.34\% & 95.09\% & 42.94 & 41534 & 121.63 \\
        10-5               & 19.94 & 0.722 & 0.411 & \textbf{13.08} & 2.94\% & 89.34\% & 95.09\% & 47.54 & 41534 & 121.63 \\
        12-6               & \textbf{19.97} & \textbf{0.723} & \textbf{0.410} & 13.08 & 2.94\% & \textbf{89.36\%} & \textbf{95.09\%} & 50.85 & 41534 & 121.63 \\
        \bottomrule
    \end{tabular}
    \end{adjustbox}
\end{table}

\begin{table}[h]
    \centering
    \caption{Effect of the token merging ratio $\rho$ on Replica and TUM with 200 input views.}
    \label{tab:merge_ratio}
    \setlength{\tabcolsep}{2pt}
    \begin{adjustbox}{max width=\linewidth}
    \begin{tabular}{@{}l*{10}{c}@{}}
        \toprule
        \multirow{2}{*}{Variant} & \multicolumn{3}{c}{RGB} & \multicolumn{4}{c}{Depth} & \multicolumn{3}{c}{Efficiency} \\
        \cmidrule(lr){2-4}\cmidrule(lr){5-8}\cmidrule(l){9-11}
        & PSNR & SSIM & LPIPS
        & RMSE & AbsRel & $\delta_{1.05}$ & $\delta_{1.10}$
        & Time & Mem & Count \\
        \midrule
        \multicolumn{11}{@{}l}{\textbf{Replica}} \\
        $\rho=0\%$         & 28.46 & 0.865 & \textbf{0.264} & 7.58 & 0.82\% & 98.51\% & 99.03\% & 76.71 & 50310 & 175.23 \\
        $\rho=30\%$        & \textbf{28.61} & \textbf{0.865} & {0.267} & \textbf{7.34} & \textbf{0.80\%} & \textbf{98.61\%} & \textbf{99.10\%} & 62.53 & 44688 & 141.02 \\
        $\rho=50\%$        & 28.26 & 0.862 & 0.277 & 7.51 & 0.84\% & 98.58\% & 99.08\% & 48.93 & 40940 & 118.21 \\
        $\rho=70\%$        & 26.95 & 0.852 & 0.304 & 8.45 & 1.05\% & 98.34\% & 98.88\% & 42.79 & 37195 & 95.40 \\
        $\rho=80\%$        & 25.61 & 0.841 & 0.327 & 9.74 & 1.38\% & 97.90\% & 98.51\% & 38.89 & 35321 & 83.99 \\
        $\rho=90\%$        & 23.63 & 0.821 & 0.356 & 11.91 & 2.16\% & 96.30\% & 97.63\% & \textbf{35.97} & \textbf{33446} & \textbf{72.59} \\
        \midrule
        \multicolumn{11}{@{}l}{\textbf{TUM}} \\
        $\rho=0\%$         & 20.10 & \textbf{0.733} & \textbf{0.385} & 13.00 & \textbf{2.86\%} & 89.35\% & 95.12\% & 76.46 & 50310 & 175.23 \\
        $\rho=30\%$        & \textbf{20.22} & 0.732 & 0.393 & \textbf{12.96} & 2.88\% & \textbf{89.45\%} & \textbf{95.15\%} & 61.53 & 45044 & 143.07 \\
        $\rho=50\%$        & 19.97 & 0.723 & 0.410 & 13.08 & 2.94\% & 89.36\% & 95.09\% & 50.85 & 41534 & 121.63 \\
        $\rho=70\%$        & 18.88 & 0.696 & 0.443 & 13.62 & 3.21\% & 88.73\% & 94.67\% & 44.53 & 38026 & 100.19 \\
        $\rho=80\%$        & 17.69 & 0.670 & 0.465 & 14.42 & 3.62\% & 87.83\% & 94.05\% & 41.20 & 36271 & 89.47 \\
        $\rho=90\%$        & 15.99 & 0.633 & 0.490 & 16.36 & 4.70\% & 85.60\% & 92.40\% & \textbf{38.45} & \textbf{34516} & \textbf{78.75} \\
        \bottomrule
    \end{tabular}
    \end{adjustbox}

    \centering
    \caption{Ablation of depth supervision, the rendering formulation, and the distance attenuation coefficient $\sigma$ on Replica and TUM with 200 input views. Underlining indicates the default settings.}
    \label{tab:ablation}
    \setlength{\tabcolsep}{2pt}
    \begin{adjustbox}{max width=\linewidth}
    \begin{tabular}{@{}l*{7}{c}@{}}
        \toprule
        \multirow{2}{*}{Variant} & \multicolumn{3}{c}{RGB} & \multicolumn{4}{c}{Depth} \\
        \cmidrule(lr){2-4}\cmidrule(l){5-8}
        & PSNR & SSIM & LPIPS
        & RMSE & AbsRel & $\delta_{1.05}$ & $\delta_{1.10}$ \\
        \midrule
        \multicolumn{8}{@{}l}{\textbf{Replica}} \\
        \multicolumn{8}{@{}l}{\textit{Depth supervision}} \\
        \underline{Full supervision} & \textbf{28.26} & \textbf{0.862} & 0.277 & \textbf{7.51} & \textbf{0.84\%} & \textbf{98.58\%} & \textbf{99.08\%} \\
        w/o depth               & 27.62 & 0.855 & \textbf{0.277} & 10.32 & 1.99\% & 95.40\% & 97.78\% \\
        w/o GT depth            & 27.41 & 0.849 & 0.288 & 8.76 & 1.03\% & 97.62\% & 98.72\% \\
        \midrule
        \multicolumn{8}{@{}l}{\textit{Training / Rendering}} \\
        \underline{VolRen / VolRen} & \textbf{28.26} & \textbf{0.862} & \textbf{0.277} & \textbf{7.51} & \textbf{0.84\%} & \textbf{98.58\%} & \textbf{99.08\%} \\
        3DGS / 3DGS             & 25.94 & 0.823 & 0.366 & 12.69 & 2.65\% & 90.17\% & 94.56\% \\
        3DGS / VolRen             & 26.05 & 0.825 & 0.364 & 10.78 & 1.73\% & 95.26\% & 97.93\% \\
        VolRen / 3DGS             & 27.78 & 0.857 & 0.283 & 13.09 & 2.96\% & 89.19\% & 93.44\% \\
        \midrule
        \multicolumn{8}{@{}l}{\textit{Distance attenuation coefficient $\sigma$}} \\
        \underline{$\sigma=0.02$} & \textbf{28.26} & \textbf{0.862} & \textbf{0.277} & 7.51 & \textbf{0.84\%} & \textbf{98.58\%} & 99.08\% \\
        $\sigma=0.05$           & 28.16 & 0.861 & 0.282 & \textbf{7.46} & 0.85\% & 98.58\% & \textbf{99.09\%} \\
        $\sigma=0.1$            & 27.76 & 0.858 & 0.291 & 7.48 & 0.87\% & 98.54\% & 99.08\% \\
        $\sigma=0.5$            & 27.53 & 0.856 & 0.296 & 7.53 & 0.88\% & 98.51\% & 99.07\% \\
        $\sigma=1000$           & 27.53 & 0.856 & 0.296 & 7.53 & 0.88\% & 98.51\% & 99.07\% \\
        \midrule
        \multicolumn{8}{@{}l}{\textbf{TUM}} \\
        \multicolumn{8}{@{}l}{\textit{Depth supervision}} \\
        \underline{Full supervision} & 19.97 & 0.723 & 0.410 & 13.08 & \textbf{2.94\%} & \textbf{89.36\%} & \textbf{95.09\%} \\
        w/o depth               & \textbf{20.33} & \textbf{0.730} & \textbf{0.398} & \textbf{12.85} & 3.21\% & 87.08\% & 94.66\% \\
        w/o GT depth            & 19.48 & 0.708 & 0.421 & 13.22 & 2.95\% & 89.09\% & 95.01\% \\
        \midrule
        \multicolumn{8}{@{}l}{\textit{Training / Rendering}} \\
        \underline{VolRen / VolRen} & \textbf{19.97} & \textbf{0.723} & \textbf{0.410} & \textbf{13.08} & \textbf{2.94\%} & \textbf{89.36\%} & \textbf{95.09\%} \\
        3DGS / 3DGS             & 18.73 & 0.681 & 0.485 & 13.29 & 3.25\% & 85.44\% & 93.67\% \\
        3DGS / VolRen             & 18.74 & 0.681 & 0.483 & 13.54 & 3.15\% & 87.33\% & 94.71\% \\
        VolRen / 3DGS             & 19.93 & 0.723 & 0.410 & 13.48 & 3.65\% & 82.89\% & 92.34\% \\
        \midrule
        \multicolumn{8}{@{}l}{\textit{Distance attenuation coefficient $\sigma$}} \\
        \underline{$\sigma=0.02$} & \textbf{19.97} & \textbf{0.723} & \textbf{0.410} & \textbf{13.08} & \textbf{2.94\%} & \textbf{89.36\%} & \textbf{95.09\%} \\
        $\sigma=0.05$           & 19.91 & 0.722 & 0.412 & 13.13 & 2.97\% & 89.20\% & 95.07\% \\
        $\sigma=0.1$            & 19.73 & 0.718 & 0.417 & 13.21 & 3.02\% & 89.01\% & 94.99\% \\
        $\sigma=0.5$            & 19.67 & 0.716 & 0.419 & 13.21 & 3.03\% & 88.93\% & 94.95\% \\
        $\sigma=1000$           & 19.67 & 0.716 & 0.419 & 13.21 & 3.03\% & 88.93\% & 94.95\% \\
        \bottomrule
    \end{tabular}
    \end{adjustbox}
\end{table}

\begin{figure*}[p]
    \centering
    \includegraphics[width=\linewidth,height=.8\textheight,keepaspectratio]{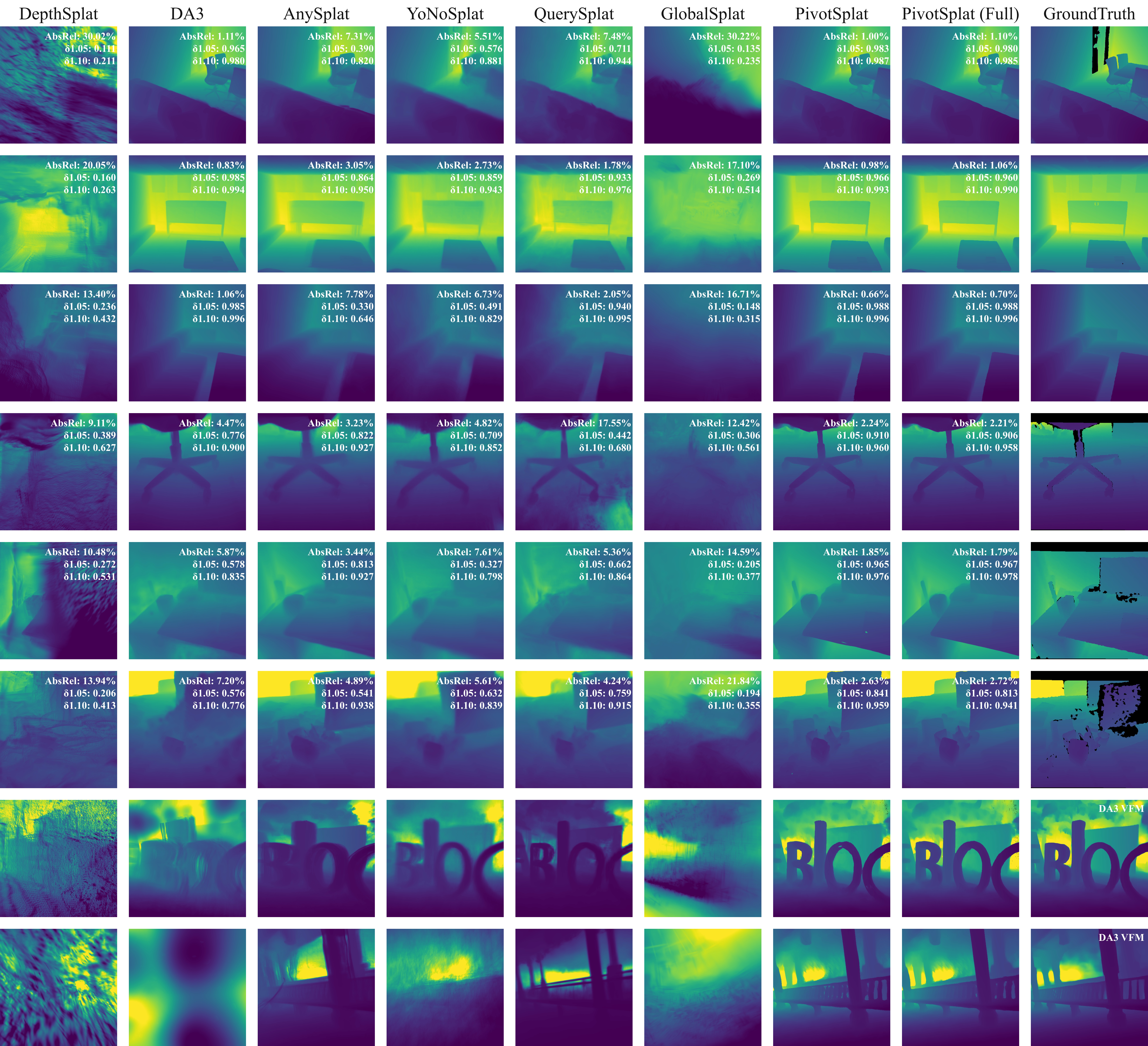}
    \caption{Qualitative comparison of depth synthesis.}
    \Description{A grid compares rendered depth maps from different methods for the same target views.}
    \label{fig:depth_view_synthesis}

    \medskip
    \begin{minipage}[t]{.53\linewidth}
    \centering
    \includegraphics[width=\linewidth]{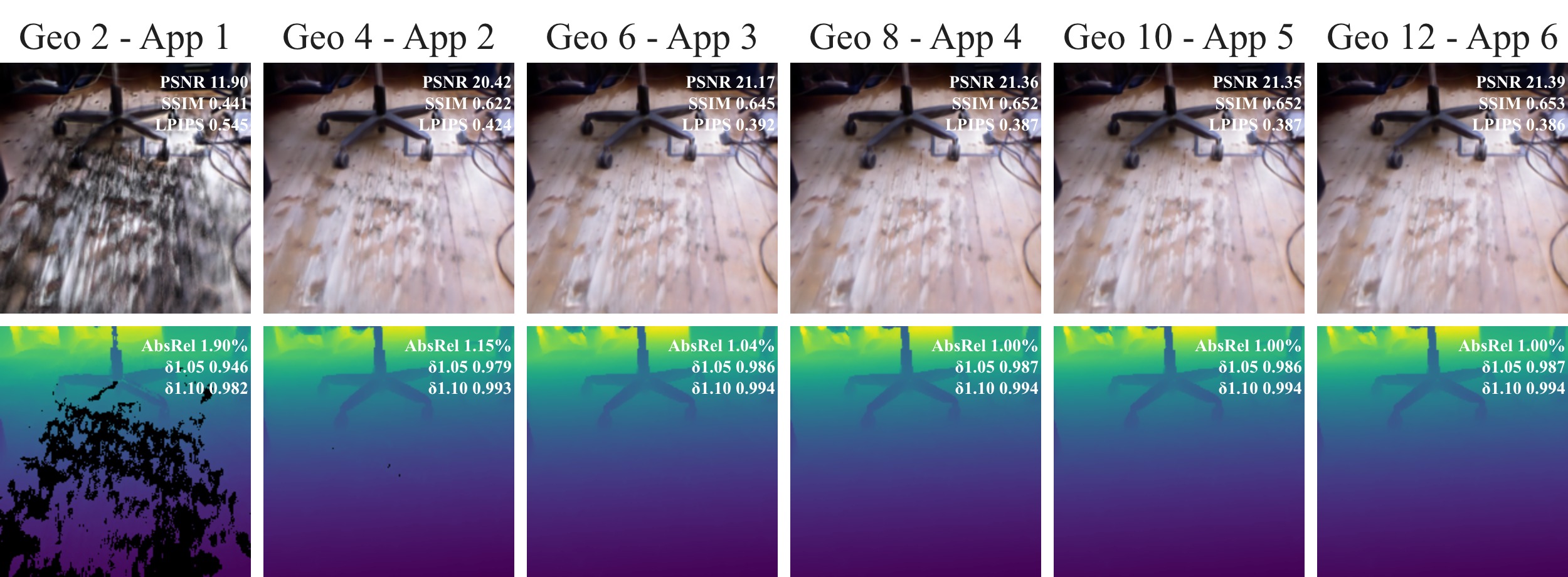}
    \caption{RGB and depth renderings at different geometry and appearance decoder iteration counts.}
    \Description{RGB renderings and depth maps are arranged by the number of decoder iterations.}
    \label{fig:attention_num}
    \end{minipage}\hfill
    \begin{minipage}[t]{.441\linewidth}
    \centering
    \includegraphics[width=\linewidth]{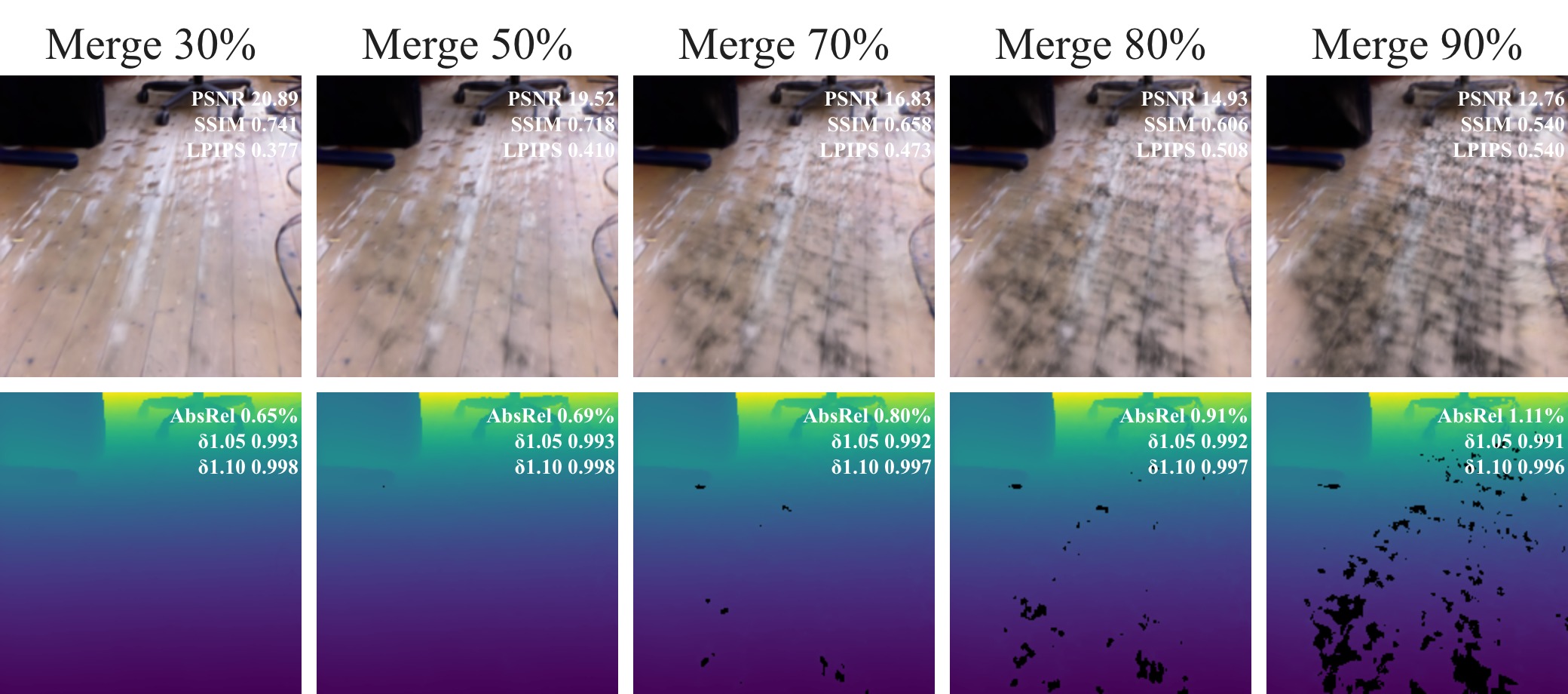}
    \caption{RGB and depth renderings at different token merging ratios $\rho$.}
    \Description{RGB renderings and depth maps are arranged by the fraction of non-pivot tokens merged.}
    \label{fig:tokenmerge_rate}
    \end{minipage}
\end{figure*}

We then evaluated how the token merging ratio $\rho$ affects accuracy and efficiency. As shown in \autoref{tab:merge_ratio} and \autoref{fig:tokenmerge_rate}, when $\rho$ increased, the Gaussian count, GPU memory usage, and inference time decreased substantially, while RGB and depth synthesis accuracy declined. Merging ratios at or below 50\% had little effect on accuracy and substantially improved efficiency. Increasing the ratio beyond 70\% produced a substantial drop in accuracy.

\subsection{Ablation Studies}

We ablated depth supervision, the rendering formulation, and the distance attenuation coefficient $\sigma$ on Replica and TUM using 200 input views, as shown in \autoref{tab:ablation}.

\subsubsection{Depth supervision.}

We removed either all depth supervision or only ground-truth depth supervision, retaining $\mathcal{L}^{\mathrm{a}}_{\mathrm{D}}$ in the latter case.  Both variants show a decline in accuracy, and demonstrate the benefit of depth supervision and the contribution of accurate geometry to appearance. The modest declines also suggest feasible self-supervised learning on RGB datasets.

\paragraph{Stochastic solid volume rendering.}
We replaced stochastic solid volume rendering (VolRen) with standard 3DGS $\alpha$-blending during training and inference. VolRen substantially improved geometric accuracy at both stages and strengthened both appearance and geometric supervision during training.

\paragraph{Distance attenuation coefficient.}

A smaller $\sigma$ increases the influence of spatial distance in \autoref{eqn:merge_sim}. At $\sigma=1000$, the similarity score depends almost entirely on cosine feature similarity. As shown in \autoref{tab:ablation}, at the same merging ratio, incorporating spatial decay substantially improved both RGB and depth synthesis accuracy. 


\section{Conclusion}
\label{sec:conclusion}

We presented PivotSplat, a geometrically accurate feed-forward 3DGS method for dense input views. As multiple views often observe the same 3D region, PivotSplat unprojects patch tokens into 3D using a frozen VFM backbone and merges redundant multi-view tokens through a training-free, similarity-based strategy. This reduces the cost of decoder attention and allows the number of Gaussians to adapt to scene content.
The Gaussian decoder separates geometry and appearance prediction and passes geometry tokens to the appearance stage. Shared weights and layer-index embeddings allow the number of decoder iterations to vary, supporting a trade-off between accuracy and speed at inference. During training, stochastic solid volume rendering enhances geometric supervision. Experiments on Replica, TUM, and DL3DV show that PivotSplat substantially outperforms existing SOTA methods in RGB and depth view synthesis across input-view settings while controlling the number of Gaussians and GPU memory usage.

Freezing the backbone substantially reduces training time and makes reconstruction quality dependent on the VFM's depth predictions, camera parameters, and patch tokens. Future work will explore joint optimization of the backbone and Gaussian decoder and extend PivotSplat to larger scenes and streaming inputs.

\clearpage

\clearpage
\bibliographystyle{ACM-Reference-Format}
\bibliography{sample-base}

@String{Computing = "Computing" }

@String{Computer = "{IEEE} Computer" }

@String{Springer = "Springer-Verlag" }

@inproceedings{wang2025vggt,
  title={Vggt: Visual geometry grounded transformer},
  author={Wang, Jianyuan and Chen, Minghao and Karaev, Nikita and Vedaldi, Andrea and Rupprecht, Christian and Novotny, David},
  booktitle={2025 IEEE/CVF Conference on Computer Vision and Pattern Recognition (CVPR)},
  pages={5294--5306},
  year={2025},
  organization={IEEE}
}

@article{kerbl20233d,
  title={3D Gaussian Splatting for Real-Time Radiance Field Rendering},
  author={Kerbl, Bernhard and Kopanas, Georgios and Leimk{\"u}hler, Thomas and Drettakis, George},
  journal={ACM Transactions on Graphics},
  volume={42},
  number={4},
  pages={139:1--139:14},
  year={2023}
}

@article{oquab2024tmlr-dinov2,
  title     = {{DINOv2: Learning Robust Visual Features Without Supervision}},
  author    = {Oquab, Maxime and Darcet, Timothée and Moutakanni, Théo and Vo, Huy V. and Szafraniec, Marc and Khalidov, Vasil and Fernandez, Pierre and Haziza, Daniel and Massa, Francisco and El-Nouby, Alaaeldin and Assran, Mido and Ballas, Nicolas and Galuba, Wojciech and Howes, Russell and Huang, Po-Yao and Li, Shang-Wen and Misra, Ishan and Rabbat, Michael and Sharma, Vasu and Synnaeve, Gabriel and Xu, Hu and Jegou, Herve and Mairal, Julien and Labatut, Patrick and Joulin, Armand and Bojanowski, Piotr},
  journal   = {Transactions on Machine Learning Research},
  year      = {2024},
  url       = {https://mlanthology.org/tmlr/2024/oquab2024tmlr-dinov2/}
}

@inproceedings{dpt,
  title={Vision transformers for dense prediction},
  author={Ranftl, Ren{\'e} and Bochkovskiy, Alexey and Koltun, Vladlen},
  booktitle={2021 IEEE/CVF International Conference on Computer Vision (ICCV)},
  pages={12159--12168},
  year={2021},
  organization={IEEE}
}

@article{rope,
  title={Roformer: Enhanced transformer with rotary position embedding},
  author={Su, Jianlin and Ahmed, Murtadha and Lu, Yu and Pan, Shengfeng and Bo, Wen and Liu, Yunfeng},
  journal={Neurocomputing},
  volume={568},
  pages={127063},
  year={2024},
  publisher={Elsevier}
}

@inproceedings{miller2024objectsasvolumes,
  title={Objects as volumes: A stochastic geometry view of opaque solids},
  author={Miller, Bailey and Chen, Hanyu and Lai, Alice and Gkioulekas, Ioannis},
  booktitle={2024 IEEE/CVF Conference on Computer Vision and Pattern Recognition (CVPR)},
  pages={87--97},
  year={2024},
  doi={10.1109/CVPR52733.2024.00017},
  organization={IEEE}
}

@inproceedings{gggs,
  title     = {Grounding Gaussian Splatting Geometry
               with Stochastic Solids},
  author    = {Zhang, Baowen and Jiang, Chenxing
               and Li, Heng and Shen, Shaojie
               and Tan, Ping},
  booktitle = {Proceedings of the SIGGRAPH Asia
               2026 Conference Papers},
  pages     = {1--12},
  year      = {2026},
  publisher = {Association for Computing Machinery},
  doi       = {10.1145/3829340.3842166}
}

@inproceedings{f4splat,
  title={F 4 Splat: Feed-Forward Predictive Densification for Feed-Forward 3D Gaussian Splatting},
  author={Kim, Injae and Kim, Chaehyeon and Bae, Minseong and Joo, Minseok and J. Kim, Hyunwoo},
  booktitle={European Conference on Computer Vision},
  pages={1--19},
  year={2026},
  organization={Springer}
}

@inproceedings{Huang2DGS2024,
    title={2D Gaussian Splatting for Geometrically Accurate Radiance Fields},
    author={Huang, Binbin and Yu, Zehao and Chen, Anpei and Geiger, Andreas and Gao, Shenghua},
    publisher = {Association for Computing Machinery},
    booktitle = {SIGGRAPH 2024 Conference Papers},
    year      = {2024},
    doi       = {10.1145/3641519.3657428}
}

@inproceedings{yeshwanth2023scannet++,
  title={Scannet++: A high-fidelity dataset of 3d indoor scenes},
  author={Yeshwanth, Chandan and Liu, Yueh-Cheng and Nie{\ss}ner, Matthias and Dai, Angela},
  booktitle={2023 IEEE/CVF International Conference on Computer Vision (ICCV)},
  pages={12--22},
  year={2023},
  organization={IEEE}
}

@inproceedings{ling2024dl3dv,
  title={Dl3dv-10k: A large-scale scene dataset for deep learning-based 3d vision},
  author={Ling, Lu and Sheng, Yichen and Tu, Zhi and Zhao, Wentian and Xin, Cheng and Wan, Kun and Yu, Lantao and Guo, Qianyu and Yu, Zixun and Lu, Yawen and others},
  booktitle={2024 IEEE/CVF Conference on Computer Vision and Pattern Recognition (CVPR)},
  pages={22160--22169},
  year={2024},
  organization={IEEE}
}

@InProceedings{Infinite,
    author    = {Raistrick, Alexander and Lipson, Lahav and Ma, Zeyu and Mei, Lingjie and Wang, Mingzhe and Zuo, Yiming and Kayan, Karhan and Wen, Hongyu and Han, Beining and Wang, Yihan and Newell, Alejandro and Law, Hei and Goyal, Ankit and Yang, Kaiyu and Deng, Jia},
    title     = {Infinite Photorealistic Worlds Using Procedural Generation},
    booktitle = {Proceedings of the IEEE/CVF Conference on Computer Vision and Pattern Recognition (CVPR)},
    month     = {June},
    year      = {2023},
    pages     = {12630-12641}
}

@article{straub2019replica,
  title={The Replica Dataset: A Digital Replica of Indoor Spaces},
  author={Straub, Julian and Whelan, Thomas and Ma, Lingni and others},
  journal={arXiv preprint arXiv:1906.05797},
  year={2019}
}

@inproceedings{tum,
  title={A benchmark for the evaluation of RGB-D SLAM systems},
  author={Sturm, J{\"u}rgen and Engelhard, Nikolas and Endres, Felix and Burgard, Wolfram and Cremers, Daniel},
  booktitle={2012 IEEE/RSJ international conference on intelligent robots and systems},
  pages={573--580},
  year={2012},
  organization={IEEE}
}

@article{ssim,
  title={Image quality assessment: Unifying structure and texture similarity},
  author={Ding, Keyan and Ma, Kede and Wang, Shiqi and Simoncelli, Eero P},
  journal={IEEE transactions on pattern analysis and machine intelligence},
  volume={44},
  number={5},
  pages={2567--2581},
  year={2020},
  publisher={IEEE}
}

@inproceedings{lpips,
  title={The unreasonable effectiveness of deep features as a perceptual metric},
  author={Zhang, Richard and Isola, Phillip and Efros, Alexei A and Shechtman, Eli and Wang, Oliver},
  booktitle={2018 IEEE/CVF conference on computer vision and pattern recognition},
  pages={586--595},
  year={2018},
  organization={IEEE}
}

@inproceedings{wang2026volsplat,
  title={Volsplat: Rethinking feed-forward 3d gaussian splatting with voxel-aligned prediction},
  author={Wang, Weijie and Chen, Yeqing and Zhang, Zeyu and Liu, Hengyu and Wang, Haoxiao and Feng, Zhiyuan and Qin, Wenkang and Chen, Feng and Bian, Jia-Wang and Zhu, Zheng and others},
  booktitle={European Conference on Computer Vision},
  pages={1--19},
  year={2026},
  organization={Springer}
}

@inproceedings{xu2025depthsplat,
  title={Depthsplat: Connecting gaussian splatting and depth},
  author={Xu, Haofei and Peng, Songyou and Wang, Fangjinhua and Blum, Hermann and Barath, Daniel and Geiger, Andreas and Pollefeys, Marc},
  booktitle={2025 IEEE/CVF Conference on Computer Vision and Pattern Recognition (CVPR)},
  pages={16453--16463},
  year={2025},
  organization={IEEE}
}

@article{jiang2025anysplat,
  title={Anysplat: Feed-forward 3d gaussian splatting from unconstrained views},
  author={Jiang, Lihan and Mao, Yucheng and Xu, Linning and Lu, Tao and Ren, Kerui and Jin, Yichen and Xu, Xudong and Yu, Mulin and Pang, Jiangmiao and Zhao, Feng and others},
  journal={ACM Transactions on Graphics (TOG)},
  volume={44},
  number={6},
  pages={1--16},
  year={2025},
  publisher={ACM},
  location={{New York, NY, USA}}
}

@inproceedings{ye2026yonosplat,
  title={Yonosplat: You only need one model for feedforward 3d gaussian splatting},
  author={Ye, Botao and Chen, Boqi and Xu, Haofei and Barath, Daniel and Pollefeys, Marc},
  booktitle={International Conference on Learning Representations},
  volume={2026},
  pages={39852--39871},
  year={2026}
}

@inproceedings{da3,
 author = {Lin, Haotong and Chen, Sili and Liew, Jun Hao and Chen, Donny Y. and Li, Zhenyu and Zhao, Yang and Peng, Sida and Guo, Hengkai and Zhou, Xiaowei and Shi, Guang and Feng, Jiashi and Kang, Bingyi},
 booktitle = {International Conference on Learning Representations},
 editor = {C. Vondrick and B. Hariharan and C. Raffel and L. Pinto and D. Yang and A. Faust},
 pages = {141261--141285},
 title = {Depth Anything 3: Recovering the Visual Space from Any Views},
 url = {https://proceedings.iclr.cc/paper_files/paper/2026/file/e4cd50120b6d7e8daff1749d6bbaa889-Paper-Conference.pdf},
 volume = {2026},
 year = {2026}
}

@article{li2026querysplat,
  title={QuerySplat: Decoupling geometry and appearance representations in 3DGS prediction},
  author={Li, Yinglong and Shen, Donghui and Zhang, Xiaoyu and Ye, Zhichao and Wu, Hongyu and Hao, Aimin and Zhang, Guofeng and Liu, Haomin},
  journal={arXiv preprint arXiv:2608.01186},
  year={2026}
}

@inproceedings{itkin2026globalsplat,
  title={GlobalSplat: Efficient feed-forward 3D gaussian splatting via global scene tokens},
  author={Itkin, Roni and Issachar, Noam and Keypur, Yehonatan and Chen, Xingyu and Chen, Anpei and Benaim, Sagie},
  booktitle={European Conference on Computer Vision},
  pages={171--189},
  year={2026},
  organization={Springer}
}

@Article{3dgs,
      author       = {Kerbl, Bernhard and Kopanas, Georgios and Leimk{\"u}hler, Thomas and Drettakis, George},
      title        = {3D Gaussian Splatting for Real-Time Radiance Field Rendering},
      journal      = {ACM Transactions on Graphics},
      number       = {4},
      volume       = {42},
      month        = {July},
      year         = {2023},
      url          = {https://repo-sam.inria.fr/fungraph/3d-gaussian-splatting/}
}

@inproceedings{charatan2024pixelsplat,
  title={pixelsplat: 3d gaussian splats from image pairs for scalable generalizable 3d reconstruction},
  author={Charatan, David and Li, Sizhe Lester and Tagliasacchi, Andrea and Sitzmann, Vincent},
  booktitle={2024 IEEE/CVF Conference on Computer Vision and Pattern Recognition (CVPR)},
  pages={19457--19467},
  year={2024},
  organization={IEEE}
}

@article{mildenhall2021nerf,
  title={Nerf: Representing scenes as neural radiance fields for view synthesis},
  author={Mildenhall, Ben and Srinivasan, Pratul P and Tancik, Matthew and Barron, Jonathan T and Ramamoorthi, Ravi and Ng, Ren},
  journal={Communications of the ACM},
  volume={65},
  number={1},
  pages={99--106},
  year={2021},
  publisher={ACM}
}

@inproceedings{qi2017pointnet,
  title={Pointnet: Deep learning on point sets for 3d classification and segmentation},
  author={Qi, Charles R and Su, Hao and Mo, Kaichun and Guibas, Leonidas J},
  booktitle={Proceedings of the IEEE conference on computer vision and pattern recognition},
  pages={652--660},
  year={2017}
}

@inproceedings{wang2018pixel2mesh,
  title={Pixel2mesh: Generating 3d mesh models from single rgb images},
  author={Wang, Nanyang and Zhang, Yinda and Li, Zhuwen and Fu, Yanwei and Liu, Wei and Jiang, Yu-Gang},
  booktitle={European conference on computer vision},
  pages={55--71},
  year={2018},
  organization={Springer}
}

@inproceedings{r2n2,
  title={3d-r2n2: A unified approach for single and multi-view 3d object reconstruction},
  author={Choy, Christopher B and Xu, Danfei and Gwak, JunYoung and Chen, Kevin and Savarese, Silvio},
  booktitle={European conference on computer vision},
  pages={628--644},
  year={2016},
  organization={Springer}
}

@inproceedings{GaussianSurfels,
  title={High-quality surface reconstruction using gaussian surfels},
  author={Dai, Pinxuan and Xu, Jiamin and Xie, Wenxiang and Liu, Xinguo and Wang, Huamin and Xu, Weiwei},
  booktitle={ACM SIGGRAPH 2024 conference papers},
  pages={1--11},
  year={2024}
}

@article{chen2024pgsr,
  title={Pgsr: Planar-based gaussian splatting for efficient and high-fidelity surface reconstruction},
  author={Chen, Danpeng and Li, Hai and Ye, Weicai and Wang, Yifan and Xie, Weijian and Zhai, Shangjin and Wang, Nan and Liu, Haomin and Bao, Hujun and Zhang, Guofeng},
  journal={IEEE Transactions on Visualization and Computer Graphics},
  volume={31},
  number={9},
  pages={6100--6111},
  year={2024},
  publisher={IEEE}
}

@article{zhang2026radegs,
  title={Rade-gs: Rasterizing depth in gaussian splatting},
  author={Zhang, Baowen and Fang, Chuan and Shrestha, Rakesh and Liang, Yixun and Long, Xiao-Xiao and Tan, Ping},
  journal={ACM Transactions on Graphics},
  volume={45},
  number={2},
  pages={1--14},
  year={2026},
  publisher={ACM, New York, NY}
}

@inproceedings{gaussianwrapping,
  title={From blobs to spokes: High-fidelity surface reconstruction via oriented gaussians},
  author={Gomez, Diego and Gu{\'e}don, Antoine and Maruani, Nissim and Gong, Bingchen and Ovsjanikov, Maks},
  booktitle={European Conference on Computer Vision},
  pages={54--72},
  year={2026},
  organization={Springer}
}

@inproceedings{colmapsfm,
  title={Structure-from-motion revisited},
  author={Schonberger, Johannes L and Frahm, Jan-Michael},
  booktitle={Proceedings of the IEEE conference on computer vision and pattern recognition},
  pages={4104--4113},
  year={2016}
}

@inproceedings{colmapmvs,
  title={Pixelwise view selection for unstructured multi-view stereo},
  author={Sch{\"o}nberger, Johannes L and Zheng, Enliang and Frahm, Jan-Michael and Pollefeys, Marc},
  booktitle={European conference on computer vision},
  pages={501--518},
  year={2016},
  organization={Springer}
}

@inproceedings{yang2025fast3r,
  title={Fast3r: Towards 3d reconstruction of 1000+ images in one forward pass},
  author={Yang, Jianing and Sax, Alexander and Liang, Kevin J and Henaff, Mikael and Tang, Hao and Cao, Ang and Chai, Joyce and Meier, Franziska and Feiszli, Matt},
  booktitle={2025 IEEE/CVF Conference on Computer Vision and Pattern Recognition (CVPR)},
  pages={21924--21935},
  year={2025},
  organization={IEEE}
}

@article{CUT3R,
  title={Continuous 3D Perception Model with Persistent State},
  author={Wang, Qianqian and Zhang, Yifei and Holynski, Aleksander and Efros, Alexei A and Kanazawa, Angjoo},
  journal={arXiv preprint arXiv:2501.12387},
  year={2025}
}

@article{wang2025pi3,
  title={{$\pi^3$}: Permutation-Equivariant Visual Geometry Learning},
  author={Wang, Yifan and Zhou, Jianjun and Zhu, Haoyi and Chang, Wenzheng and Zhou, Yang and Li, Zizun and Chen, Junyi and Pang, Jiangmiao and Shen, Chunhua and He, Tong},
  journal={arXiv preprint arXiv:2507.13347},
  year={2025}
}

@article{streamVGGT,
      title={Streaming 4D Visual Geometry Transformer}, 
      author={Dong Zhuo and Wenzhao Zheng and Jiahe Guo and Yuqi Wu and Jie Zhou and Jiwen Lu},
      journal={arXiv preprint arXiv:2507.11539},
      year={2025}
}

@misc{deng2025vggtlong,
      title={VGGT-Long: Chunk it, Loop it, Align it -- Pushing VGGT's Limits on Kilometer-scale Long RGB Sequences}, 
      author={Kai Deng and Zexin Ti and Jiawei Xu and Jian Yang and Jin Xie},
      year={2025},
      eprint={2507.16443},
      archivePrefix={arXiv},
      primaryClass={cs.CV},
      url={https://arxiv.org/abs/2507.16443}, 
}

@inproceedings{wang2026httm,
  title={Httm: Head-wise temporal token merging for faster vggt},
  author={Wang, Weitian and Meiner, Lukas and Shubham, Rai and De La Parra, Cecilia and Kumar, Akash},
  booktitle={Proceedings of the IEEE/CVF Conference on Computer Vision and Pattern Recognition},
  pages={26379--26388},
  year={2026}
}

@article{shen2025fastvggt,
  title={FastVGGT: Training-Free Acceleration of Visual Geometry Transformer},
  author={Shen, You and Zhang, Zhipeng and Qu, Yansong and Cao, Liujuan},
  journal={arXiv preprint arXiv:2509.02560},
  year={2025}
}

@inproceedings{chen2024mvsplat,
  title={Mvsplat: Efficient 3d gaussian splatting from sparse multi-view images},
  author={Chen, Yuedong and Xu, Haofei and Zheng, Chuanxia and Zhuang, Bohan and Pollefeys, Marc and Geiger, Andreas and Cham, Tat-Jen and Cai, Jianfei},
  booktitle={European conference on computer vision},
  pages={370--386},
  year={2024},
  organization={Springer}
}

@inproceedings{noposplat,
  title={No pose, no problem: Surprisingly simple 3d gaussian splats from sparse unposed images},
  author={Ye, Botao and Liu, Sifei and Xu, Haofei and Li, Xueting and Pollefeys, Marc and Yang, Ming-Hsuan and Peng, Songyou},
  booktitle={International Conference on Learning Representations},
  volume={2025},
  pages={54009--54033},
  year={2025}
}

@article{smart2024splatt3r,
  title={Splatt3r: Zero-shot gaussian splatting from uncalibrated image pairs},
  author={Smart, Brandon and Zheng, Chuanxia and Laina, Iro and Prisacariu, Victor Adrian},
  journal={arXiv preprint arXiv:2408.13912},
  year={2024}
}

@inproceedings{wang2024dust3r,
  title={Dust3r: Geometric 3d vision made easy},
  author={Wang, Shuzhe and Leroy, Vincent and Cabon, Yohann and Chidlovskii, Boris and Revaud, Jerome},
  booktitle={2024 IEEE/CVF Conference on Computer Vision and Pattern Recognition (CVPR)},
  pages={20697--20709},
  year={2024},
  organization={IEEE}
}

@misc{wang2026pi4,
  title         = {{$\pi^4$}: A Foundation Model for {4D} Scene Geometry and Motion},
  author        = {Wang, Yifan and Zhao, Weiguang and Yang, Ni and Guo, Haoyu and Dong, Junting and Zhang, Weinan and Shen, Chunhua},
  year          = {2026},
  eprint        = {2611.23144},
  archivePrefix = {arXiv},
  primaryClass  = {cs.CV},
  url           = {https://arxiv.org/abs/2611.23144}
}

\end{document}